\documentclass[aps,prx, reprint,superscriptaddress]{revtex4-2}
\usepackage{graphicx}
\usepackage[dvipsnames]{xcolor}
\usepackage{booktabs}
\usepackage{comment}
\usepackage[colorlinks=true, linkcolor=blue, citecolor=blue, urlcolor=blue]{hyperref}
\usepackage{amsmath}
\usepackage{amssymb}

\newcommand{\btheta}{{\boldsymbol{\theta}}}

\begin{document}

\title{From Generalization to Memorization: Training Regimes of Diffusion Models for Scientific Datasets}

\author{M.~Noor}
\email[Corresponding author: ]{mehdi.noor@universite-paris-saclay.fr}
\affiliation{Université Paris-Saclay, CNRS, Institut d'Astrophysique Spatiale, 91405 Orsay, France}
\affiliation{Centre national d’études spatiales (CNES), France}

\author{T.~Bonnaire}
\affiliation{Université Paris-Saclay, CNRS, Institut d'Astrophysique Spatiale, 91405 Orsay, France}

\author{A.~Decelle}
\affiliation{Escuela Técnica Superior de Ingenieros Industriales, Universidad Politécnica de Madrid, Calle de José Gutiérrez Abascal 2, Madrid 28006, Spain}
\affiliation{GISC - Grupo Interdisciplinar de Sistemas Complejos 28040 Madrid, Spain}

\author{N.~Aghanim}
\affiliation{Université Paris-Saclay, CNRS, Institut d'Astrophysique Spatiale, 91405 Orsay, France}

  \begin{abstract}
  Diffusion models achieve state-of-the-art performance on generative tasks across a wide range of disciplines. In scientific domains, however, limited training data causes models to overfit and memorize quickly, hindering them from achieving the high statistical fidelity needed for scientific analysis. We follow the training dynamics of diffusion models through four successive training regimes: distribution learning, generalization, overfitting, and memorization. Training U-Net diffusion models on four datasets, ranging from natural images to physical fields from cosmological and turbulence simulations, we find that larger models overfit and memorize earlier, whereas larger datasets delay the onset of both and improve the quality of the generated distribution. These regimes also tend to set in later for data of higher intrinsic dimension, and we find that augmenting a small dataset with basic symmetries delays their onset about as much as training on an equally large set of independent samples. In the overfitting regime, basic statistics (the probability density function and the power spectrum) of the generated distribution deviate from the target before any sample is characterized as memorized by standard metrics. We propose a simple analytical model of overfitting, based on the partial pull of a generated sample toward a training sample, that reproduces the power deficit observed in trained models. Once a large fraction of samples is memorized, the summary statistics return toward those of the training set, so that statistical fidelity alone does not indicate generalization. Losses, memorization metrics, and summary statistics must therefore be monitored together to decide when to stop training.

  \end{abstract}
  \maketitle

\section{\label{sec_intro}Introduction}

In recent years, diffusion models \citep{sohldickstein2015deepunsupervisedlearningusing, ho2020denoisingdiffusionprobabilisticmodels, song2021scorebasedgenerativemodelingstochastic}  have emerged as one of the leading classes of generative models, due to their excellent performance across a wide range of generative tasks. Their applications have expanded rapidly across many domains, ranging from high-quality image, video, and audio generation \citep[e.g., ][]{rombach2022highresolutionimagesynthesislatent, liu2024sorareviewbackgroundtechnology, kong2021diffwaveversatilediffusionmodel, liu2023audioldmtexttoaudiogenerationlatent}, to their utility in numerous scientific fields, including fluid dynamics, protein structure design, and cosmology \citep[e.g., ][]{Boxho_2025, Watson2023RFdiffusion, zhao2023diffusionmodelconditionallygenerate, 10.1093/mnras/stae1818,refId0}. The rise in their application can be attributed to their ability to learn complex, high-dimensional data distributions and generate realistic, diverse samples \citep[e.g., ][]{rombach2022highresolutionimagesynthesislatent}. In image synthesis, diffusion models have achieved state-of-the-art sample quality, outperforming prior leading generative models such as generative adversarial networks \citep[GANs,][]{goodfellow2014generativeadversarialnetworks, dhariwal2021diffusionmodelsbeatgans}, which in comparison, are susceptible to training instabilities and mode collapse \citep[e.g., ][]{salimans2016improvedtechniquestraininggans, thanhtung2020catastrophicforgettingmodecollapse, metz2017unrolledgenerativeadversarialnetworks, gulrajani2017improvedtrainingwassersteingans}.

Previous theoretical studies \citep{Biroli2024Dynamical, li2024goodscoredoeslead} have shown that, when diffusion models learn the empirical score of the training set exactly, their reverse generative process can produce samples that closely resemble or reproduce training samples, leading to memorization. Trained diffusion models are nevertheless capable of generalizing well beyond their training samples in practice. This has been attributed to both the inductive biases in the network architecture, such as the locality and translation equivariance of convolutional networks \citep{kadkhodaie2023learningmultiscalelocalconditional, kamb2025analytictheorycreativityconvolutional}, and the training dynamics: the features needed to generalize are learned early in training, while memorization only emerges later, at a time that grows with the training set size \cite{bonnaire2025diffusionmodelsdontmemorize, urfin2026learnmemorizespectralbias, favero2026bigger}, while also depending on the model and training configuration \citep[e.g., ][]{bonnaire2025diffusionmodelsdontmemorize, gu2025memorizationdiffusionmodels, pmlr-v291-wu25a}.

Even before memorization begins, diffusion models go through overfitting, during which their learned score moves toward the empirical score of the training set, degrading the generated distribution. In kernel models trained in the lazy regime, the test loss rises and the generated covariance degrades before the samples collapse onto the training set \cite{Latourelle2026}. Overfitting the score is harmful to the generated distribution \citep{urfin2026doubledescentmalignoverfitting, farghly2026benign} and can bias it toward the training samples even before the test loss reaches its minimum \cite{garnierbrun2026biasedgeneralizationdiffusionmodels}. In U-Nets \citep{ronneberger2015unetconvolutionalnetworksbiomedical} trained on natural images, the distance between the generated and target distributions has also been found to first rise and then fall again during training \citep{marion2026understandingdiffusionmodelsrequires}.

Large and diverse training sets are known to delay overfitting and memorization \cite{bonnaire2025diffusionmodelsdontmemorize}, but they are often out of reach in scientific applications, where each sample comes from expensive simulations \cite{kay2015community, brunton2020machine, Schaye_2023, Hern_ndez_Aguayo_2023} or costly measurements \cite{chen2021synthetic}. Diffusion and other generative models are nevertheless increasingly trained on such data, for instance to build fast emulators of cosmological \cite{Schanz_2024, rouhiainen2024superresolutionemulationlargecosmological, mishra2026cosmofoldfastgenerationupscaling, Riveros_2025, lee2026bindbaryonicinpaintingdeep} or turbulence \cite{kohl2023benchmarking, Li_2024} simulations, for probabilistic weather forecasting \cite{price2025gencast, Li2024generative}, or medical imaging \cite{kazerouni2023diffusion}, where memorization has been reported, especially for small datasets \cite{kazerouni2023diffusion, Akbar2025Beware, pan2026probingcosmologydiffusionmodels}. The samples generated by such models are meant to be used in statistical analyses, such as covariance estimates from many realizations \cite{Hartlap2007why} for galaxy surveys \citep[e.g., ][]{2025,desicollaboration2016desiexperimentisciencetargeting}, simulation-based inference \cite{Cranmer2020SBI, Bairagi_2025}, or ensemble forecasts. Hence, what matters is the ability of diffusion models to generate samples that accurately reproduce the summary statistics of interest, such as the power spectrum (two-point statistics), which requires an accuracy at the percent level \cite{Schneider_2016} for analyses of upcoming surveys in cosmology. Recent work \cite{pan2026probingcosmologydiffusionmodels} also shows that a lack of generalization can make parameter estimates in cosmology overconfident. Consequently, monitoring the training regimes of diffusion models and how the statistics of the generated samples evolve along them is essential for scientific applications.

\begin{figure*}[htbp]
    \centering
    \makebox[\textwidth][c]{
    \includegraphics[width=\textwidth]{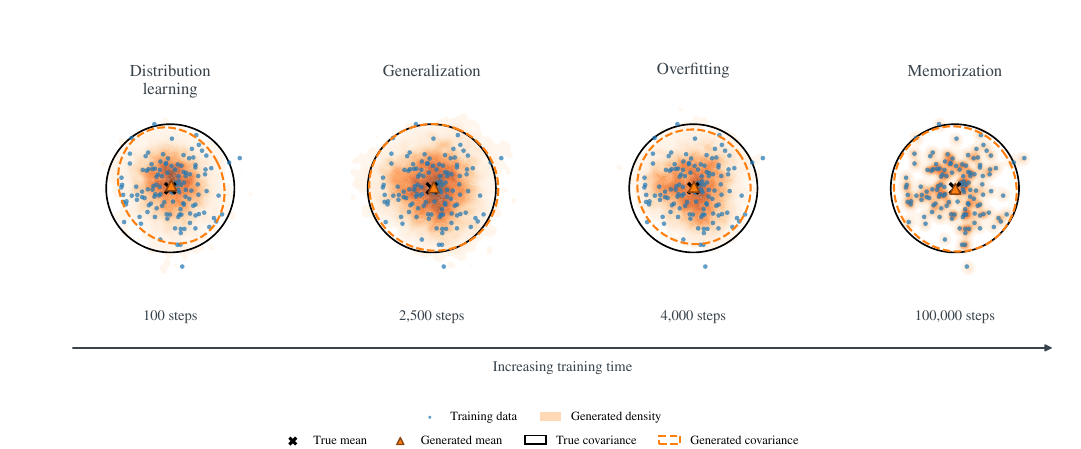}
    \hspace{6.9mm}%
    }
    \caption{\label{fig:transitory_regimes_loss_sketch}Training regimes of a diffusion model trained on $N=128$ samples of an isotropic Gaussian distribution in $d=8$ dimensions, projected onto the first two coordinates. Blue dots show the training samples, and the orange shading shows a kernel density estimate of $5000$ generated samples. Black and orange markers show the true and generated means, and the solid black and dashed orange curves show the true and generated 95\% covariance ellipses.\label{fig:training_regimes}}
\end{figure*}

In this work, we follow diffusion models along their training trajectory, which goes through four successive training regimes identified from the losses and the generated samples: distribution learning, generalization, overfitting, and memorization. During distribution learning, the training and test losses, $\mathcal{L}_{\mathrm{train}}$ and $\mathcal{L}_{\mathrm{test}}$, decrease rapidly as the model's weights undergo large updates. In the generalization regime, both losses plateau and the statistics of the generated samples agree best with those of the data. With extended training, the model enters the overfitting regime, where $\mathcal{L}_{\mathrm{test}}$ rises while $\mathcal{L}_{\mathrm{train}}$ undergoes a second descent, and in which the statistical agreement between generated and training samples progressively degrades. Further training leads to the onset of memorization, where generated samples start to reproduce training samples. Once a large fraction of samples is memorized, the statistics of the generated samples approach those of the training set again. Figure~\ref{fig:transitory_regimes_loss_sketch} shows what these regimes do to the generated distribution of a fully connected residual network trained on $N=128$ samples of an isotropic Gaussian distribution in $d=8$ dimensions. The generated samples quickly acquire the correct mean, but their covariance is initially too small and proceeds to match that of the true distribution in the generalization regime. When overfitting begins, the generated covariance shrinks again while the mean remains correct. Finally, the generated density concentrates around the training samples for large enough training times, so that the covariance approaches that of the training set again.

To study these regimes in realistic settings, we train U-Net diffusion models on four datasets from natural images to physical fields (e.g., dark matter density or compressible magnetohydrodynamic turbulence). Considering dark matter density fields, we vary the number of model parameters $P$ and the dataset size $N$, and study the impact of intrinsic dimension and data augmentation on the regime transitions. We locate the four main regimes using the losses, as well as metrics computed on the generated distribution, such as the memorization fraction and PRIVET \cite{szatkownik2026privet}, a measure of whether the generated samples lie unusually close to the training data. Our main results are the following:
\begin{itemize}
    \item The four regimes appear in all datasets. Larger models overfit and memorize earlier, while larger datasets delay the onset of both. This aligns with previous findings from \cite{bonnaire2025diffusionmodelsdontmemorize, favero2026bigger, marion2026understandingdiffusionmodelsrequires}.
    \item At fixed $P$ and $N$, overfitting and memorization tend to set in later for data of higher intrinsic dimension.
    \item Data augmentation with rotations and flips delays overfitting and memorization about as much as training on an equally large number of independent samples.
    \item In the overfitting regime, the statistics of the generated samples are biased before any sample is memorized, characterized by a narrowing of the one-point density and a consistent dip in the generated power spectrum.
    \item A simple model in which the last steps of the backward process pull the generated sample toward a training sample reproduces the sign of the power deficit observed in trained U-Nets, providing a simple framework to study the impact of overfitting on the generated distribution.
    \item Once a large fraction of the generated samples exhibit memorization, their statistics return toward those of the training set, so that statistical fidelity alone does not indicate generalization.
\end{itemize}
There is therefore no single diagnostic that alone captures the transition from generalization to memorization. The memorization fraction misses the overfitting regime, while the train and test loss indicators do not necessarily align with the generated statistics.

Section~\ref{sec_methodology} introduces the framework of diffusion models and describes our experimental setup. In Sect.~\ref{sec_metrics}, we present several metrics utilized to identify the training regimes and to estimate the complexity of the data. This is followed by a description of the summary statistics employed to assess the fidelity of generated data in Sect.~\ref{sec_summary_stats}. Section~\ref{sec_trans_regimes} presents the regimes across datasets and explains the power deficit in a simple analytical model of overfitting. We finally study the impact of several factors (dataset size, model size, and data augmentation) on the transitions in \ref{sec_impact_on_trans_regimes}, followed by a summary of our work in Sect.~\ref{sec_conclusion}.

\section{\label{sec_methodology}Methodology}

    \subsection{Diffusion models}
    Diffusion models are currently among the state-of-the-art generative models capable of learning complex data distributions. Their central concept revolves around two corresponding processes: a data sample, $\mathbf{x}(0)\sim p_{0}$, is corrupted with the progressive addition of noise described by a fixed forward stochastic process, and a reverse stochastic process that learns to transform noise back into structured data through a trained neural network. In continuous time, the forward process is governed by the solution to an Itô stochastic differential equation \citep[SDE,][]{song2021scorebasedgenerativemodelingstochastic},
    \begin{equation}
        \mathrm{d}\mathbf{x} = f(\mathbf{x}, t)\mathrm{d}t + g(t)\mathrm{d}\mathbf{w},
        \label{eq:forward_sde}
    \end{equation}
    where $f(\cdot, t)$ is the drift coefficient of $\mathbf{x}(t)$, $g(t)$ is the diffusion coefficient, and $\mathbf{w}$ represents a standard Wiener process. Generating data is then achieved by solving its corresponding reverse-time SDE of a similar form \citep{ANDERSON1982313},
    \begin{equation}
        \mathrm{d}\mathbf{x} = \left[f(\mathbf{x}, t) - g^{2}(t)\nabla_{\mathbf{x}}\log{p_{t}}(\mathbf{x})\right]\mathrm{d}t + g(t)\mathrm{d}\mathbf{\bar{w}},
        \label{eq:reverse_sde}
    \end{equation}
    where $\bar{\mathbf{w}}$ is a Wiener process where time runs in reverse from $t=T$ to $t=0$, having negative infinitesimal time increments, $\mathrm{d}t$. Equation (\ref{eq:reverse_sde}) presents an additional term called the score function, $\nabla_{\mathbf{x}}\log{p_{t}(\mathbf{x})}$, defined as the gradient of the log-probability density at time $t$. Since the score is generally not known analytically for complex, high-dimensional data distributions, it can be approximated by the training of a neural network, $\mathbf{s}_{\theta}(\mathbf{x}, t)$, on the available set of training data, $\{\mathbf{x}^{(n)}\}_{n=1, \ldots, N}$.

    In this work, we adopt the denoising diffusion probabilistic model (DDPM) framework \citep{sohldickstein2015deepunsupervisedlearningusing, ho2020denoisingdiffusionprobabilisticmodels}, which discretizes Eqs.~(\ref{eq:forward_sde}) and (\ref{eq:reverse_sde}). With the following variance-preserving choices of the drift and diffusion coefficients, $f(\mathbf{x}, t) = -\frac{1}{2}\beta(t)\mathbf{x}(t)$ and $g(t) = \sqrt{\beta(t)}$, where $\beta(t)$ is a monotonically increasing noise schedule that controls the level of noise injection over time, the distribution of $\mathbf{x}(t)\sim p_{t}$ converges to $\mathcal{N}(\mathbf{0}, \mathbf{I})$ as $t\rightarrow T$. With these coefficients, discretizing Eq.~(\ref{eq:forward_sde}) gives the DDPM forward process,
    \begin{equation}
        \mathbf{x}_{t} = \sqrt{1 - \beta_{t}}\mathbf{x}_{t-1} + \sqrt{\beta_{t}}\boldsymbol{\epsilon}_{t-1},
        \label{eq:discrete_fp}
    \end{equation}
    where $\boldsymbol{\epsilon}_{t-1}\sim\mathcal{N}(\mathbf{0}, \mathbf{I})$. We now associate discretized variables with a subscript $t$, with $\beta_{t}\equiv\beta(t)\Delta t$. Similarly, Eq.~(\ref{eq:reverse_sde}) can be discretized with the same choice of $f$ and $g$ to obtain the DDPM reverse process,
    \begin{equation}
        \mathbf{x}_{t-1} = \frac{1}{\sqrt{1-\beta_{t}}}\left[\mathbf{x}_{t} - \frac{\beta_{t}}{\sqrt{1 - \bar{\alpha}_{t}}}\boldsymbol{\epsilon}_{\theta}(\mathbf{x}_{t}, t)\right] + \sqrt{\beta_{t}}\boldsymbol{\epsilon}_{t},
        \label{eq:discrete_rp}
    \end{equation}
    where $\bar{\alpha}_{t}\equiv \prod^{t}_{i=1}(1 - \beta_{i})$ and $\boldsymbol{\epsilon}_{\theta}$ is the neural network prediction of the noise injected into the data at discrete timesteps during the forward process. We implement the following simplified loss objective from \cite{ho2020denoisingdiffusionprobabilisticmodels},
    \begin{equation}
       \mathcal{L}(\btheta) = \frac{1}{T}\sum_{t=1}^T \mathbb{E}_{\mathbf{x}_0, \boldsymbol{\epsilon}}\left[\lVert \boldsymbol{\epsilon} - \boldsymbol{\epsilon}_\btheta(\mathbf{x}_t, t) \rVert_2^2 \right],
       \label{eq:loss_mse}
   \end{equation}
   which is minimized during training in order to approximate the noise injected during the forward process, or equivalently the score \citep{Robbins1956, miyasawa1961, song2021scorebasedgenerativemodelingstochastic}.

    \subsection{\label{sec_exp_setup}Experimental setup}
    This work investigates how the training regimes of diffusion models depend on the number of model parameters $P$, the dataset size $N$, the complexity of diverse training data types, and their augmentation. As a result, multiple training runs are executed over $2\times10^{6}$ iterations, with model checkpoints typically saved every $10^{4}$ iterations. To investigate each factor independently, we keep the remaining settings fixed to analyze its effect on the onset of successive training regimes.
    
    \paragraph*{Model architecture.} Our diffusion models employ a U-Net \citep{ronneberger2015unetconvolutionalnetworksbiomedical}, comprising convolutional encoder and decoder parts linked by skip-connections. We utilize four downsampling blocks to encode training data into a lower-dimensional latent space, and four upsampling blocks to decode them back to their original dimensionality. For varying model sizes, we modify the channel widths, as well as the number and resolution of self-attention layers in the architecture, with all other hyperparameters fixed. Further details on our model architecture and choice of hyperparameters are provided in Appendix \ref{model_arc_setup_section}.

    \paragraph*{Training data.} To assess how the nature and complexity of different datasets, going from physical fields to natural images, relate to the evolution of training regimes, we carry out training runs on four different types of data: dark matter (DM) density fields, density fields of compressible magnetohydrodynamic (MHD) turbulence simulations, Gaussian random fields, and natural images from CIFAR-$10$. Across these runs, we keep $P$ and $N$ fixed, and all datasets consist of two-dimensional samples with a resolution of $32\times32$.
    
    We utilize the same set of DM field cubes as in \cite{refId0}, extracted from the \textsc{Quijote} simulation suite \citep{Villaescusa_Navarro_2020}. In particular, we consider the subset of simulations produced under the fiducial cosmology of \cite{Planck2018} at redshift $z=0$. The training datasets consist of two-dimensional patches extracted from cubes of resolution $256^{3}$. The MHD dataset is obtained from `The Well' collection of physics simulations \citep{burkhart2020catalogue, ohana2024well}. The training and test datasets are constructed from separate sets of trajectories in the MHD catalog, with patches extracted from evenly-spaced snapshots. The Gaussian random fields are constructed with a power spectrum of the form $P(k) = A[1 + (k/k_{0})^{2}]^{\gamma/2}$, where $k_{0}=0.1$. This spectrum is approximately flat for $k\ll k_{0}$, while following a power law of $\gamma$ for $k\gg k_{0}$. In particular, we carry out a training run on Gaussian fields with $A=500$ and $\gamma=-3.0$. Finally, we carry out a training run on a single class (deer) of images from CIFAR-$10$ \citep{krizhevsky2009learning}, where each class contains $5000$ training images, accompanied by $1000$ test images. Prior to training, they are converted to grayscale to match the channel width of the aforementioned datasets. For further details on different dataset constructions and their preprocessing, see Appendix \ref{app_training_data}.

    \paragraph*{Data augmentation.} To analyze the effect of data augmentation on the training trajectory of diffusion models, we construct an additional training set by augmenting the smallest DM field dataset. Retaining the original $1000$ DM samples, we apply rotations of $90^{\circ}$, $180^{\circ}$, and $270^{\circ}$, and a horizontal flip to each of the samples to extend the dataset to $5000$ samples in total. The model trained on the augmented data is then compared directly with the model trained on the original $1000$ samples and with a model trained on $5000$ unaugmented samples.

    \paragraph*{Dataset size.} We construct four DM density field training sets of varying sizes, $N_{\mathrm{train}}\in\{1000$, $5000$, $20\,000$, $80\,000\}$, without data augmentation. For training runs carried out on non-DM field data, we consider $5000$ training samples, accompanied by an independent, non-overlapping test set of $5000$ samples, with the exception of CIFAR-$10$, which only provides $1000$ test images for each class.

    \paragraph*{Model size.} To isolate the impact of the model size on the training trajectory, we carry out three independent runs of varying model sizes, $P\in\{8.1\mathrm{M}, 41.5\mathrm{M}, 93.4\mathrm{M}\}$, where $\mathrm{M}$ denotes $10^{6}$ parameters. All three configurations are trained on the same DM field training set containing ${5000}$ unaugmented samples. For each dataset type, we carry out a single training run using the $P=41.5\mathrm{M}$ configuration. Further details on the construction of model architectures with varying $P$ are provided in Appendix \ref{model_arc_setup_section}.

\section{\label{sec_metrics}Metrics}
In this section, we discuss the metrics utilized for identifying and monitoring the training regimes of diffusion models across training runs, along with estimators that quantify the complexity of different datasets.
    
    \subsection{Training and test loss}
    We monitor the training and test losses for each run across periodic model checkpoints, as their divergence is a standard way to identify the onset of overfitting. We define the point at which the onset of overfitting begins by determining the training time that corresponds to the test loss minimum. However, in addition to the loss integrated over all timesteps, as defined in Eq.~(\ref{eq:loss_mse}), we evaluate $\mathcal{L}_{\mathrm{train}}$ and $\mathcal{L}_{\mathrm{test}}$ at early individual forward diffusion timesteps, where the divergence between them is more prominent. At diffusion timestep $t$, the loss is given by
    \begin{equation}
        \mathcal{L}(\btheta_{\tau}, t) = \frac{1}{N}\sum^{N}_{n=1}\mathbb{E}_{\epsilon}\left[\lVert \epsilon - \epsilon_{\btheta_{\tau}}(\mathbf{x}^{(n)}_{t}, t) \rVert_2^2 \right],
    \end{equation}
    where $\btheta_{\tau}$ represents the model parameters after $\tau$ iterations, $N$ is the number of samples in the training or test dataset being evaluated, and $\mathbf{x}^{(n)}_{t}$ is the $n$-th sample noised at the diffusion timestep $t$, following Eq.~(\ref{eq:discrete_fp}). We denote the losses evaluated over the training and test datasets at individual timesteps as $\mathcal{L}_{\mathrm{train}}(t)$ and $\mathcal{L}_{\mathrm{test}}(t)$, respectively. Tracking both training and test losses, particularly at early diffusion timesteps, over training iterations allows us to identify and monitor the different training regimes.
    
    \subsection{\label{sec_privet}PRIVET: Proximity leakage detection via extreme value theory}
    Recently, PRIVET has been introduced as a diagnostic of overfitting and memorization in generative models \citep{szatkownik2026privet}. It uses extreme-value statistics to assess whether generated samples lie unusually close to training examples. In practice, it compares the empirical cumulative distribution functions (eCDFs) of nearest-neighbor distances between generated and training samples with a reference computed within the training set, excluding self-distances. 
    Given two datasets $A=\{\mathbf{x}_i\}_{i=1}^{N_A}$ and
    $B=\{\mathbf{y}_j\}_{j=1}^{N_B}$, we compute the pairwise distances
    $d_{ij}=\|\mathbf{x}_i-\mathbf{y}_j\|$ and the nearest-neighbor distance
    $d_i^*=\min_j d_{ij}$ for each sample in $A$.
    Their empirical cumulative distribution function is
    \begin{equation}
        \widehat{F}_{A B}(d)
        =\frac{1}{N_A}\sum_{i=1}^{N_A}
        \mathbf{1}\!\left(d_i^*\leq d\right),
    \end{equation}
    which measures the fraction of samples in $A$ lying within
    distance $d$ of at least one sample in $B$. When $A=B$,
    self-distances are excluded by taking $d_i^*=\min_{j\ne i}d_{ij}$.
    
    The lower tails of these distributions probe rare, very small distances: an excess of such events relative to the reference suggests that the model reproduces individual training examples rather than generating independent realizations of the underlying distribution. The main objective is therefore to compare the eCDF of the training set, $d_{\mathrm{Tr-Tr}}$, with the eCDF between the training and the generated samples, $d_{\mathrm{S-Tr}}$. In the latter, points that lie too close indicate a memorization phenomena, while the opposite indicates an underfitting regime.
    
    \subsection{\label{sec_mem_frac}Memorization fraction}
    At the memorization stage of diffusion models, a significant fraction of the model's generated data reproduce or closely resemble individual samples from the training set. To quantify the extent of this memorization, we compute the memorization fraction, $f_{\mathrm{mem}}$, periodically throughout each training run. A generated sample, $\mathbf{x}_{\tau}$, produced by a model trained up to $\tau$ iterations, is classified as memorized if it satisfies the following ratio criterion \citep{yoon2023diffusion}:
    \begin{equation}
        \frac{\lVert\mathbf{x}_{\tau} - \mathbf{a}^{\mu_{1}}\rVert_{2}}{\lVert\mathbf{x}_{\tau} - \mathbf{a}^{\mu_{2}}\rVert_{2}} < \lambda,
        \label{eq:mem_inequality}
    \end{equation}
    based on the $\ell_{2}$ distances of the generated sample to its first- and second-nearest neighbors from the training dataset, $\mathbf{a}^{\mu_{1}}$ and $\mathbf{a}^{\mu_{2}}$, respectively. We adopt the empirically motivated threshold value of $\lambda=1/3$ from \cite{yoon2023diffusion}, also used in the works of \cite{bonnaire2025diffusionmodelsdontmemorize, gu2025memorizationdiffusionmodels}. Generated samples that satisfy this condition lie significantly closer to one particular training sample than any other in the set, indicating that the pair of samples share a high degree of resemblance, indicating memorization. Thus, $f_{\mathrm{mem}}$ is then given by the fraction of generated samples satisfying this criterion, and memorization is detected when a sudden increase of $f_{\mathrm{mem}}$ can be observed.
    
    \subsection{\label{sec_intrinsic_dim}Intrinsic dimension}
    It is widely accepted that high-dimensional data, $\mathcal{P}\subseteq\mathbb{R}^{D}$, do not necessarily require $D$ variables to represent them; rather, they occupy a lower-dimensional manifold embedded in a higher-dimensional space, $\mathcal{M}\subseteq\mathbb{R}^{D}$. Such a manifold, occupied by each data point, $\mathbf{x}\in \mathcal{P}$, has a dimension of $\mathrm{dim}(\mathcal{M})=d\ll D$, known as the intrinsic dimension \citep[ID,][]{pope2021intrinsicdimensionimagesimpact}. The ID corresponds to the number of independent degrees of freedom that describe $\mathcal{P}$ locally, and its measure can be an effective way to quantify the complexity of training datasets, and hence the complexity of the data distribution that diffusion models must learn.
    
    \paragraph*{Two nearest neighbors estimator.} We estimate the ID using the two nearest neighbors (TWO-NN) estimator \citep{Facco_2017}. Other estimators, such as the Mackay \& Ghahramani-corrected maximum likelihood estimator of the ID \citep{NIPS2004_74934548, mackay2005}, models the counts of nearest neighbors entering a growing sphere around each sample as a Poisson process, under the assumption of a locally constant density. However, this assumption can break down as the number of considered nearest neighbors, or equivalently the neighborhood size, increases. Conversely, TWO-NN uses solely the distances $r_{1}$ and $r_{2}$ from each training sample to its first and second nearest neighbor. Consequently, this assumption only needs to hold over a smaller region, making the estimator less susceptible to curvature effects and density variations. Under this assumption, the ratio $\mu=r_{2}/r_{1}\in[1, \infty)$, has the cumulative distribution $F(\mu)=1 - \mu^{-d}$, which depends on the ID, $d$, but not explicitly on the density, $\rho$. This leads to the following equation:
    \begin{equation}
        d = -\frac{\log{[1 - F(\mu)]}}{\log{\mu}},
    \end{equation}
    such that the points $\{(\log{\mu}, -\log{[1 - F(\mu)]})\}$ lie on a straight line through the origin with slope $d$. Following \cite{Facco_2017}, for each of the $N=5000$ samples in each dataset type, we compute $\mu_{i\in[1, N]}$ and sort them in ascending order, and approximate $F$ by the empirical cumulative distribution $F^{\mathrm{emp}}(\mu_{(i)})=i/N$, where $\mu_{(i)}$ is the $i$-th smallest ratio. By fitting the points $\{(\log{\mu_{(i)}}, -\log{[1 - F^{\mathrm{emp}}(\mu_{(i)})]})\}$ with a straight line passing through the origin, its slope provides an estimate of the ID. We discard $10\%$ of the points with the highest $\mu_{i}$ for a stable fit, as done in \cite{Facco_2017}. Sharp boundaries of the manifold on which the training data lie can, however, still break the local constant density assumption. To assess the stability of the ID estimate with scale, we compute the ID on random, independent subsets of $m$ samples for a range of $m$ up to $N$, averaging the estimates over the subsets. As $m$ grows, the average nearest neighbor distances decrease, probing smaller scales. Thus, a plateau in the ID with growing $m$ indicates an estimate that is stable with scale. By evaluating the ID using TWO-NN, we quantify the complexity of different data types and thus investigate how this affects the onset of distinct regimes in the training trajectory.

\section{\label{sec_summary_stats}Summary statistics}
We introduce the summary statistics used to evaluate the fidelity of generated samples relative to the training data across periodic model checkpoints.

    \paragraph*{One-point probability density function.} The one-point probability density function (PDF) describes the probability distribution of pixel values of a field and encodes its full one-point statistical information. For each dataset type, we compute the PDF from the pixel values of $N=5000$ min-max normalized training samples (see Appendix~\ref{app_training_data}) and of the generated samples at periodic model checkpoints using $256$ bins.

    \paragraph*{Power spectrum.} In cosmology, the power spectrum \citep{1980lssu.book.....P} is a standard two-point summary statistic that quantifies the variance of a field as a function of length scale, $L\simeq 2\pi/k$, where $k$ is the wavenumber. For a statistically homogeneous and isotropic two-dimensional field $f(\mathbf{x})$, we consider its fluctuations about the mean, $\delta(\mathbf{x})=f(\mathbf{x}) - \langle f\rangle$, where $\langle f\rangle$ denotes the mean of the field. The power spectrum is then defined through the ensemble average of the product of field fluctuations in Fourier space, $\tilde{\delta}(\mathbf{k})$, and their complex conjugate,
    \begin{equation}
        \left\langle \tilde{\delta}(\mathbf{k}) \tilde{\delta}^{*}(\mathbf{k}^{\prime}) \right\rangle = (2\pi)^{2}\delta^{2}_{D}(\mathbf{k} - \mathbf{k}^{\prime})P(k),
        \label{eq:mps}
    \end{equation}
    where $\delta^{2}_{D}$ is the two-dimensional Dirac delta function, and the prefactor reflects the two-dimensional nature of the fields. $P(k)$ is computed by radially averaging over bins in $k\equiv\lVert \mathbf{k}\rVert$ up to the Nyquist frequency, $k_{\mathrm{Nyq}}$.

    \section{\label{sec_trans_regimes}Training regimes of diffusion models}
    We now present the results of the metrics and summary statistics introduced in Sects.~\ref{sec_metrics} and \ref{sec_summary_stats} for the training runs on each of the four dataset types, showcasing how the evolution of training regimes are affected by intrinsic dataset characteristics and complexity.

    \subsection{\label{sec_trans_regimes_varying_datasets}Training regimes across dataset types}

    \begin{figure*}[htbp]
        \centering
        \raisebox{1.30em}{\includegraphics[width=0.198\textwidth]{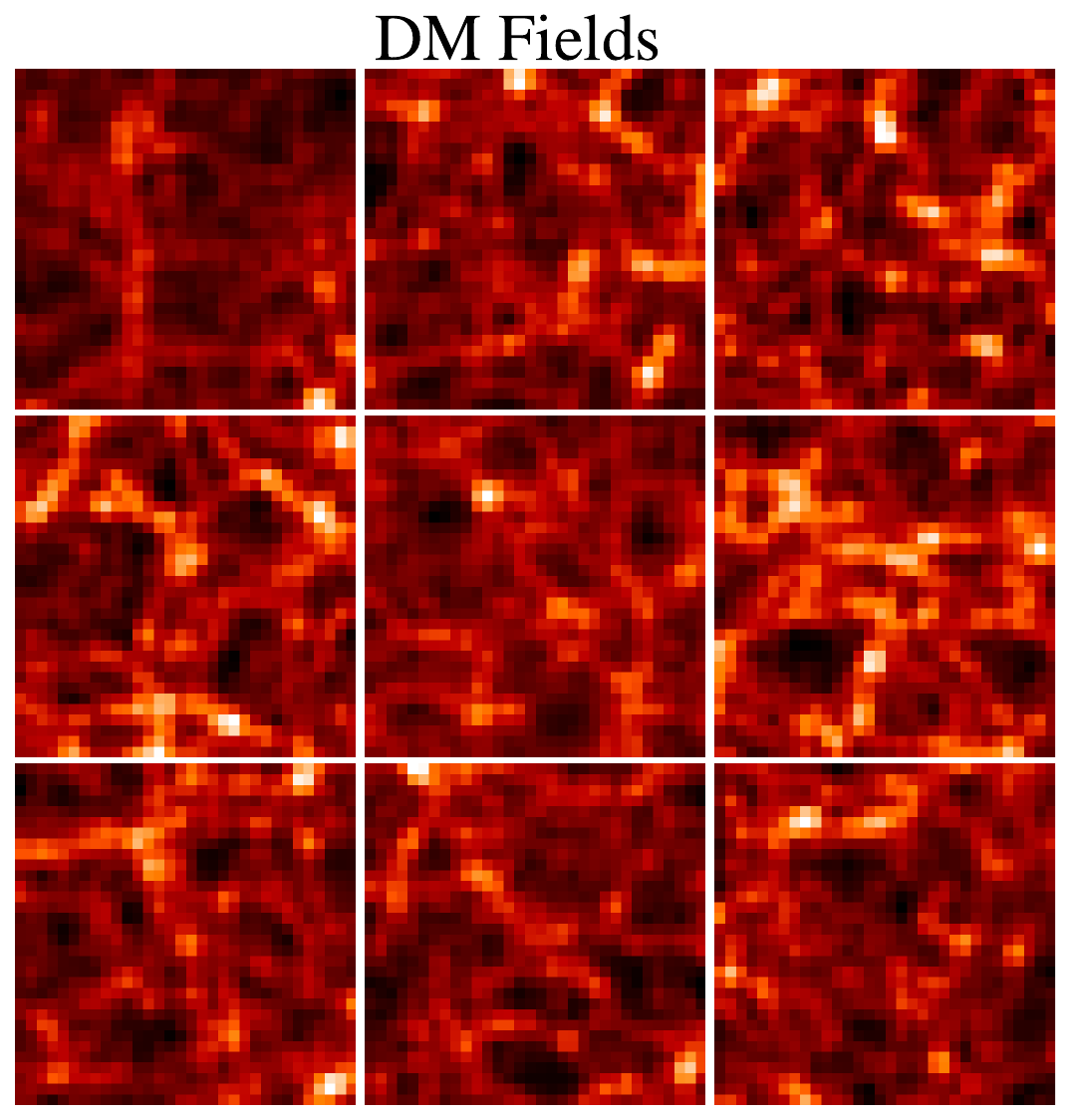}}
        \includegraphics[width=0.265\textwidth]{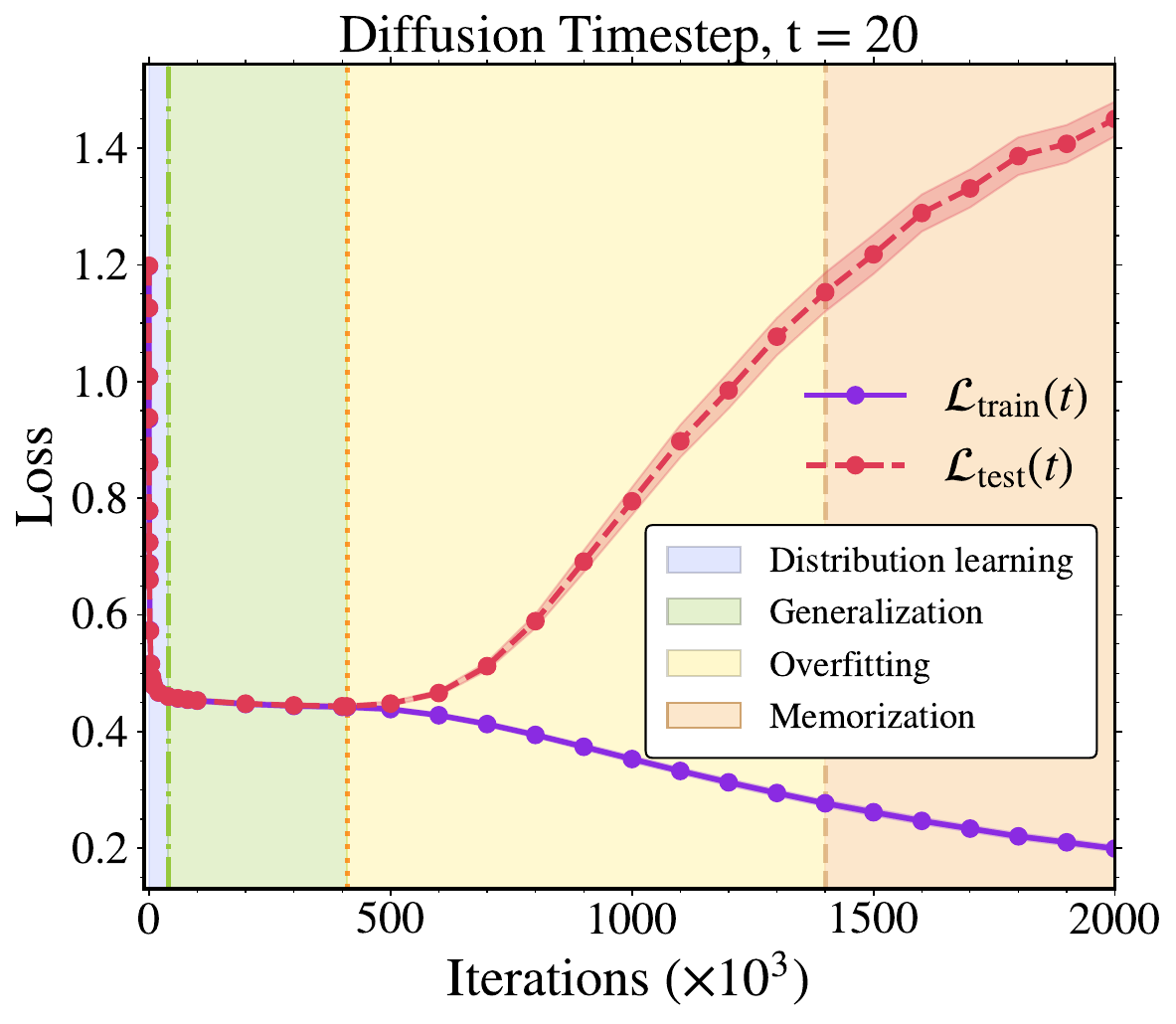}
        \includegraphics[width=0.299\textwidth]{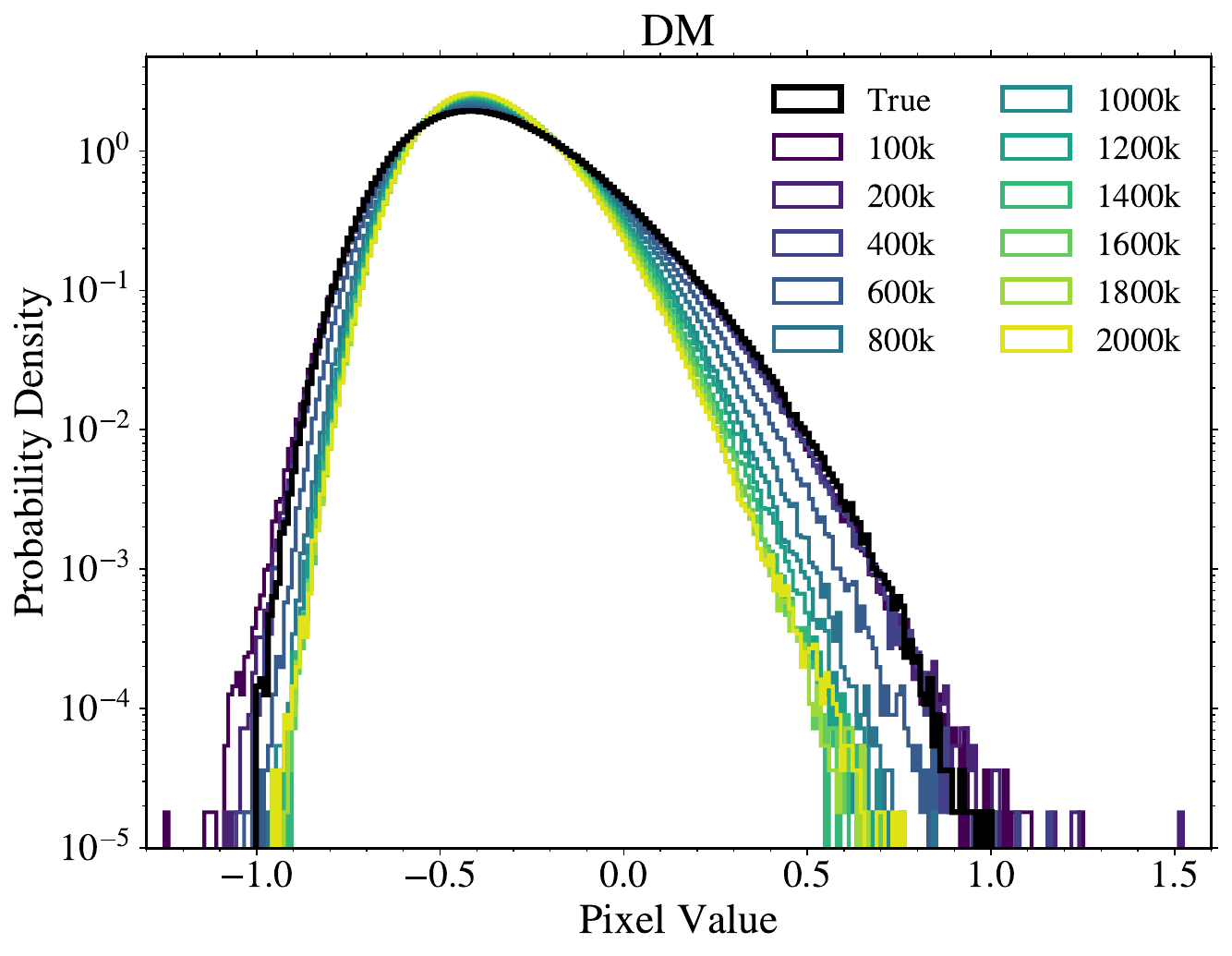}
        \raisebox{0.2em}{\includegraphics[width=0.220\textwidth]{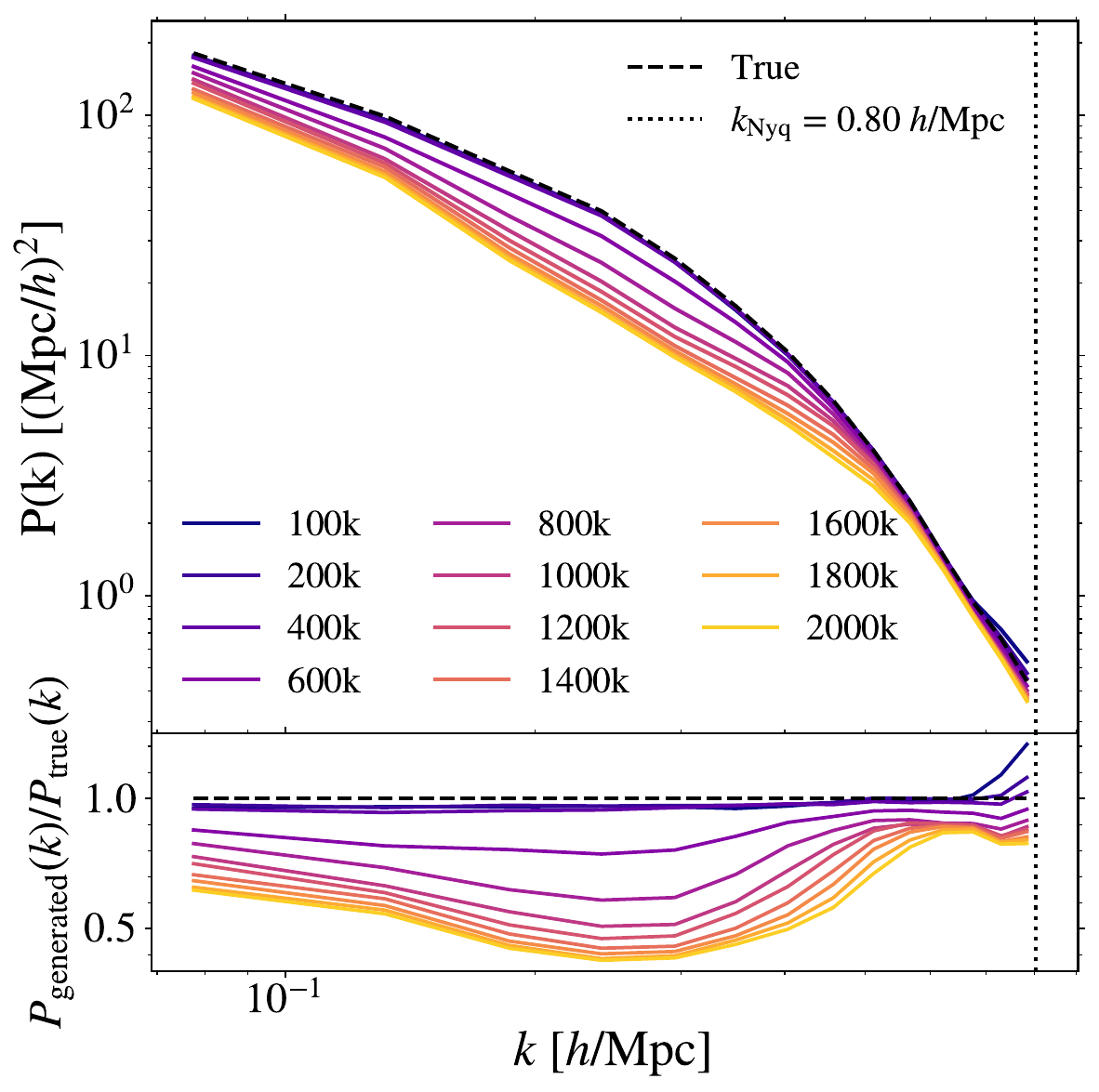}}
        \\[0.4em]
        \raisebox{1.30em}{\includegraphics[width=0.198\textwidth]{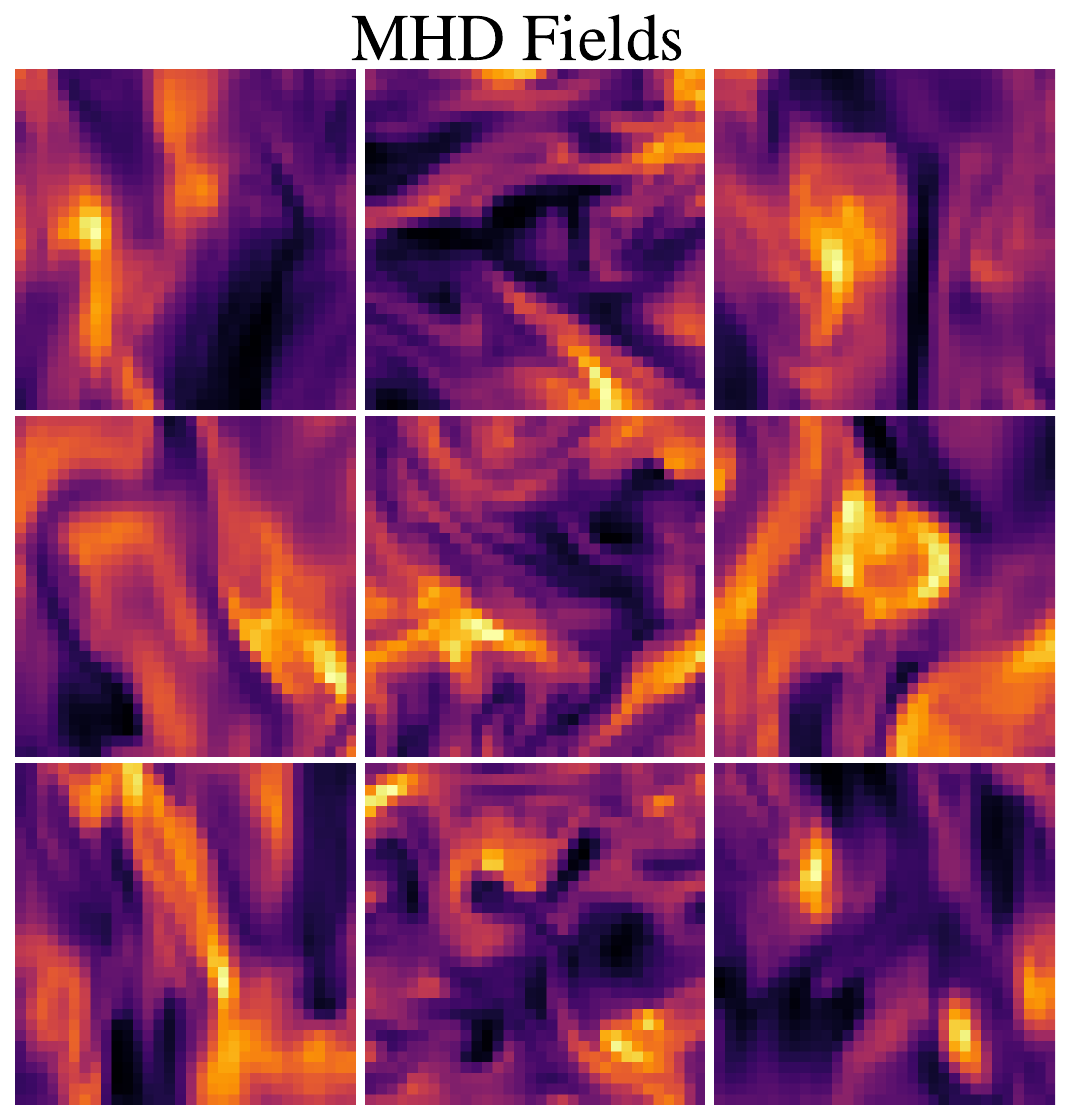}}
        \includegraphics[width=0.265\textwidth]{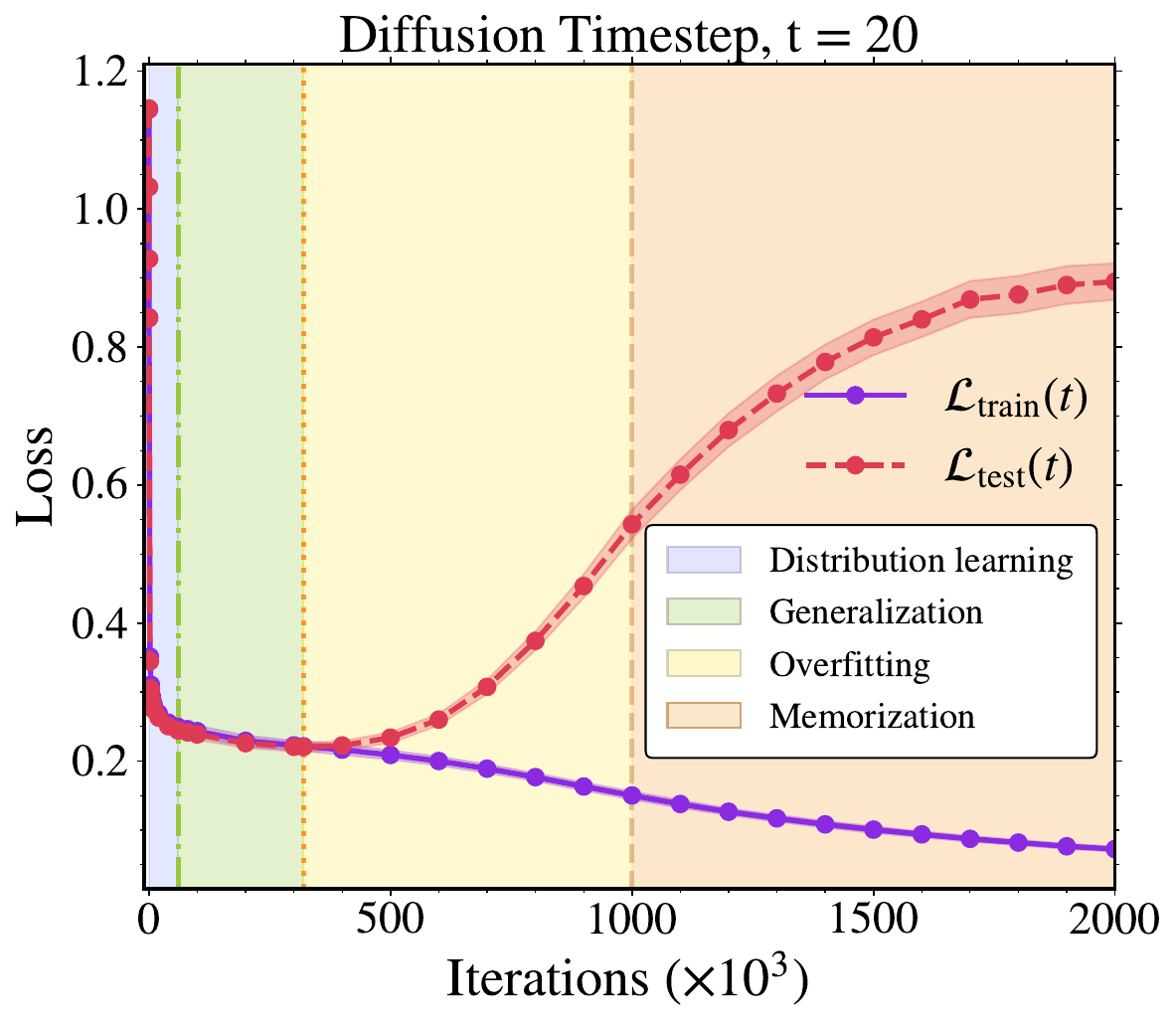}
        \includegraphics[width=0.299\textwidth]{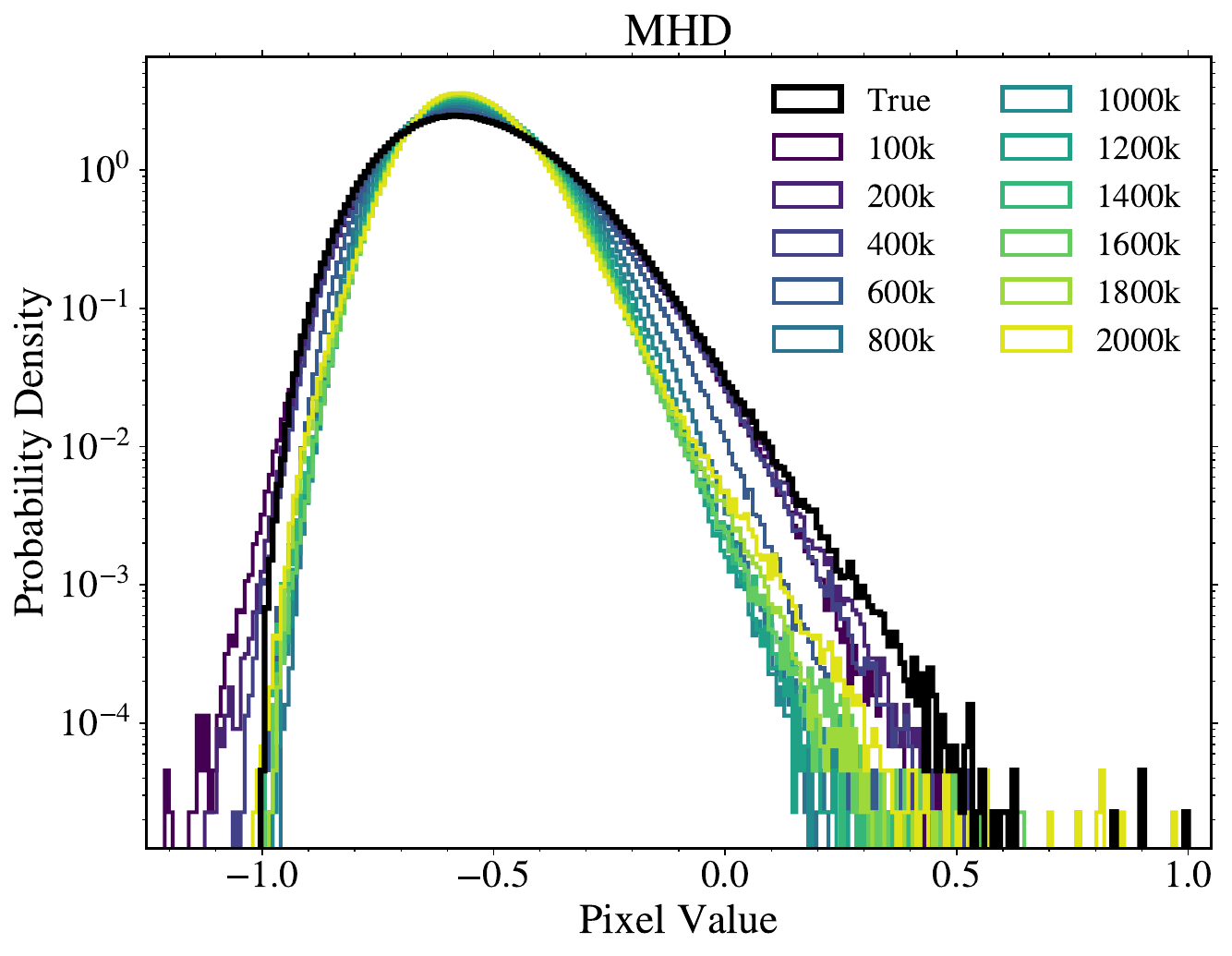}
        \raisebox{0.2em}{\includegraphics[width=0.220\textwidth]{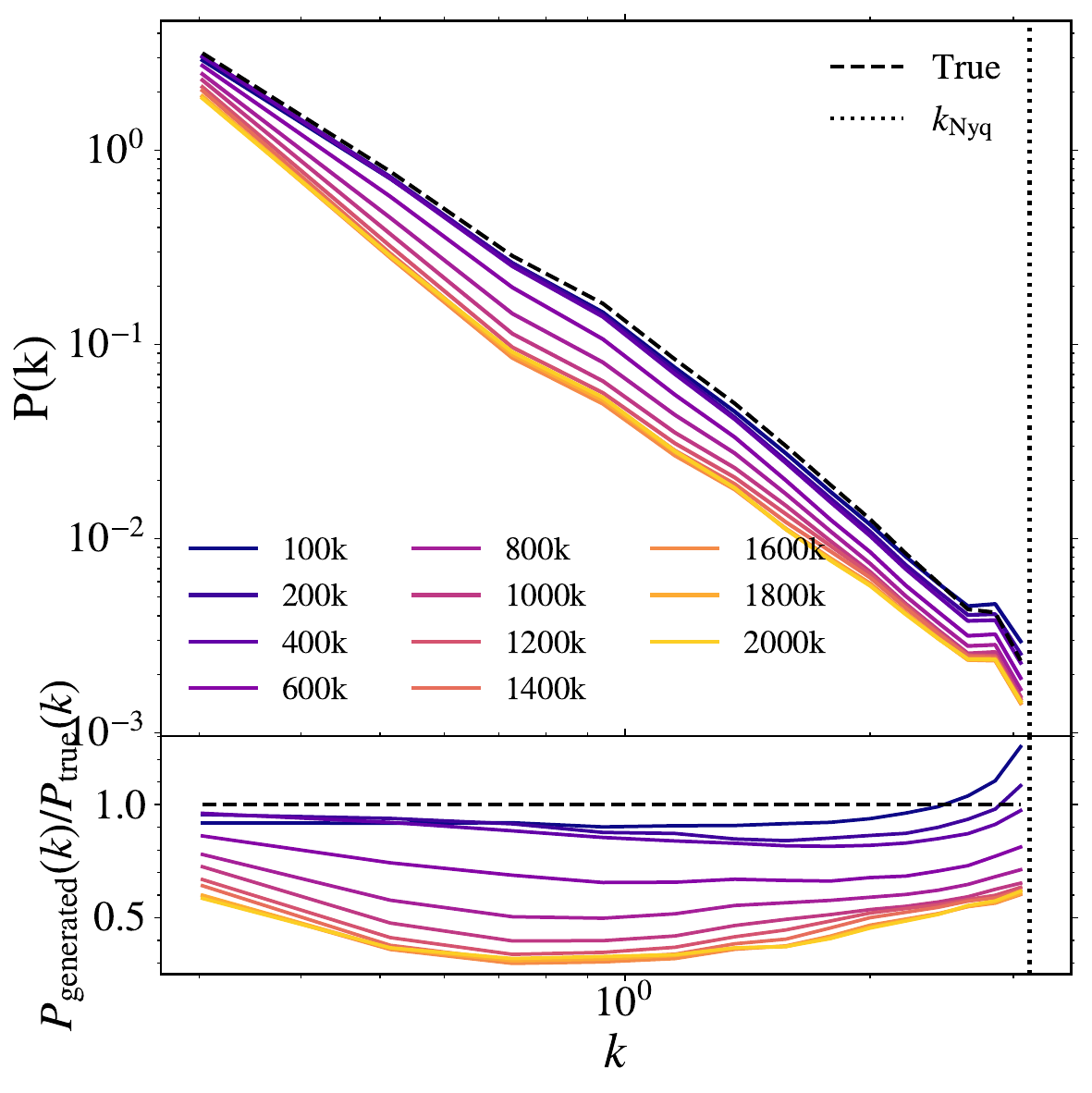}}
        \\[0.4em]
        \raisebox{1.30em}{\includegraphics[width=0.198\textwidth]{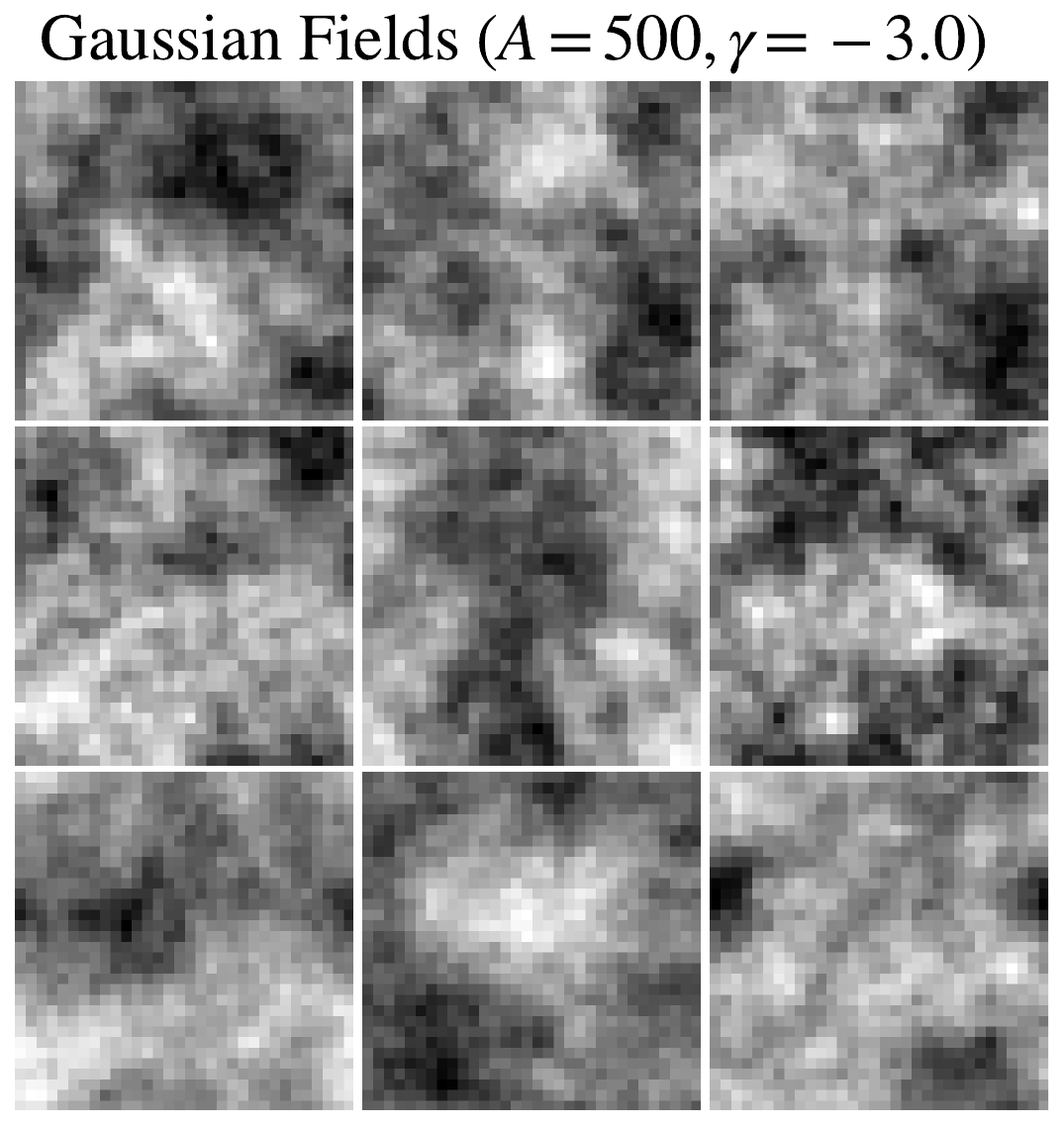}}
        \includegraphics[width=0.265\textwidth]{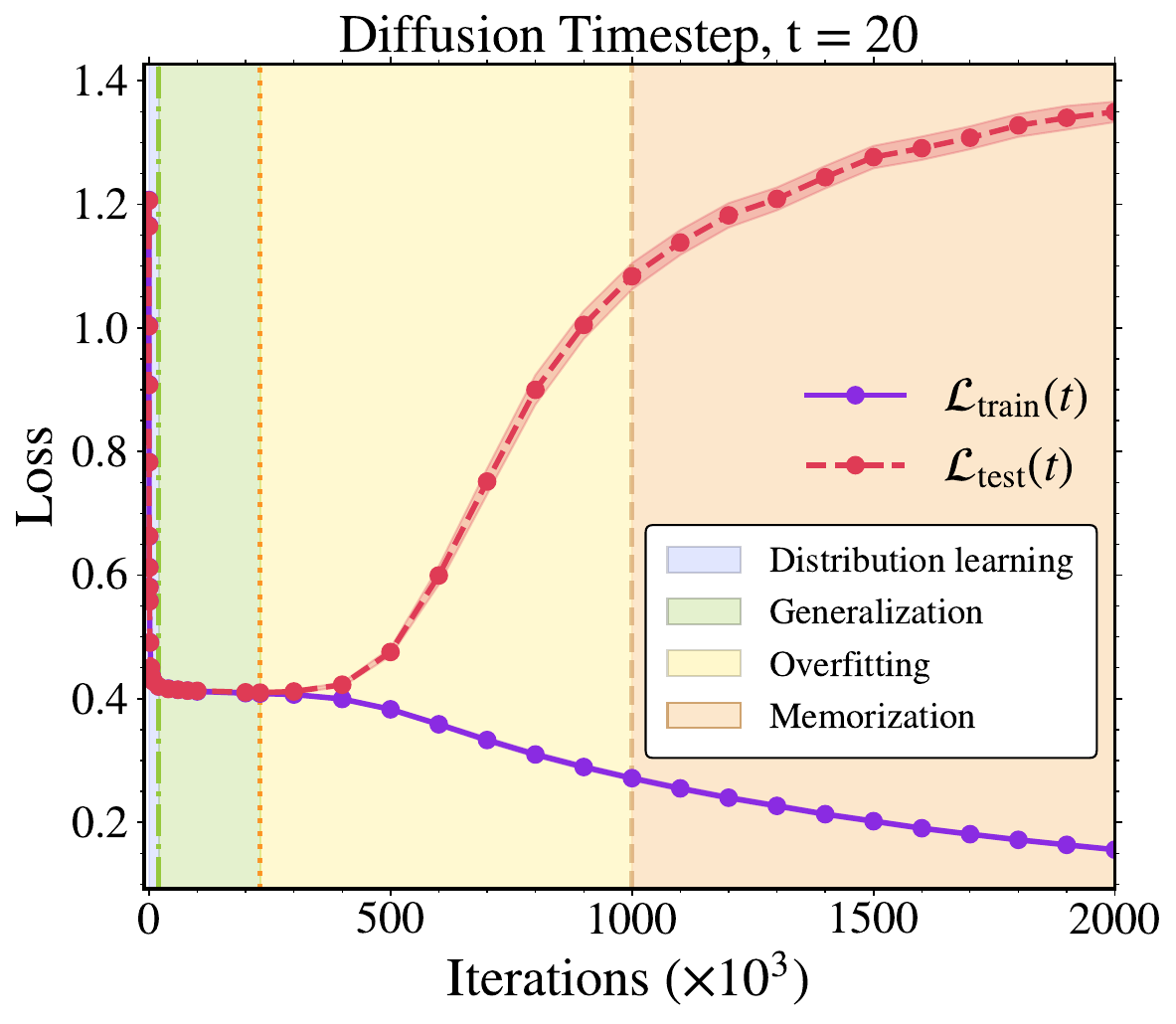}
        \includegraphics[width=0.299\textwidth]{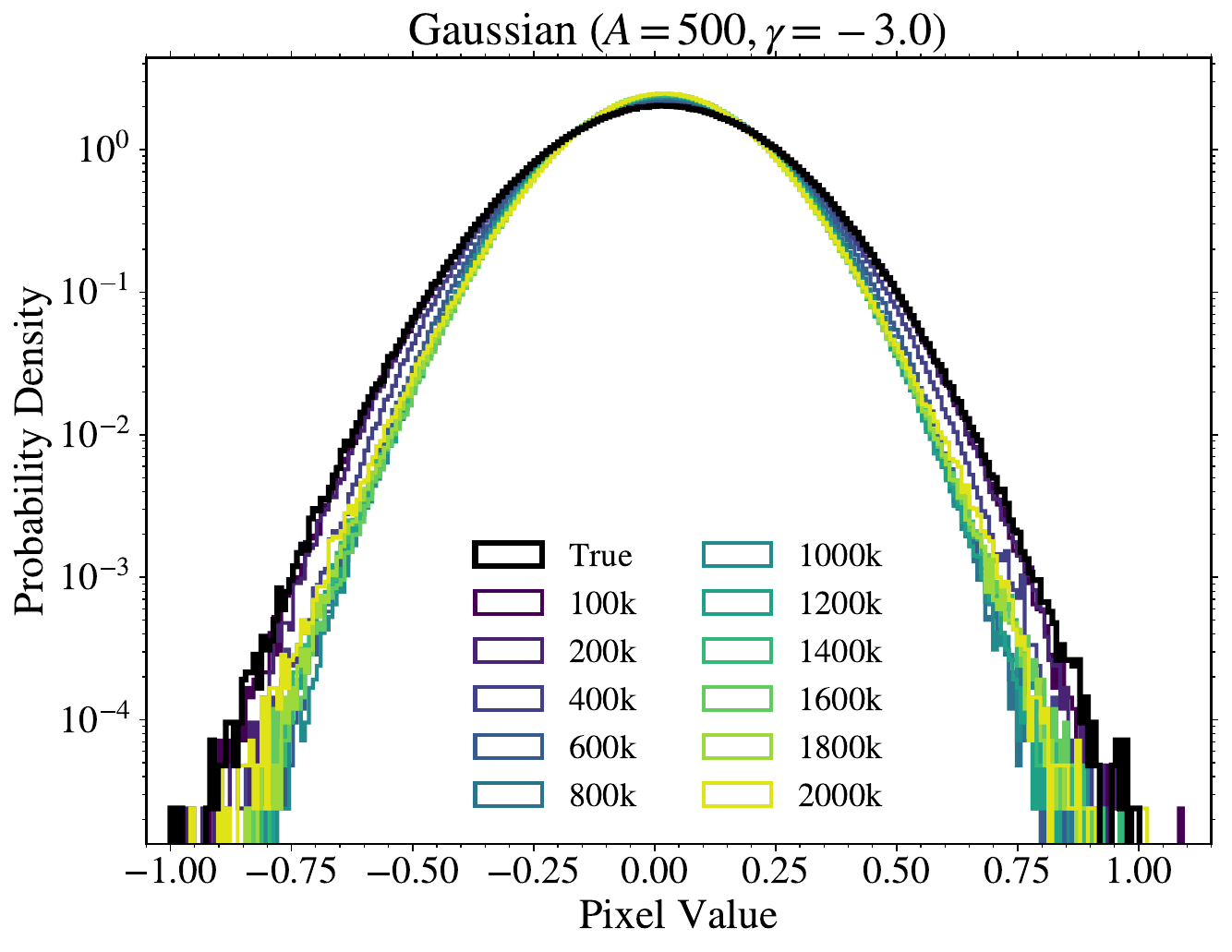}
        \raisebox{0.2em}{\includegraphics[width=0.220\textwidth]{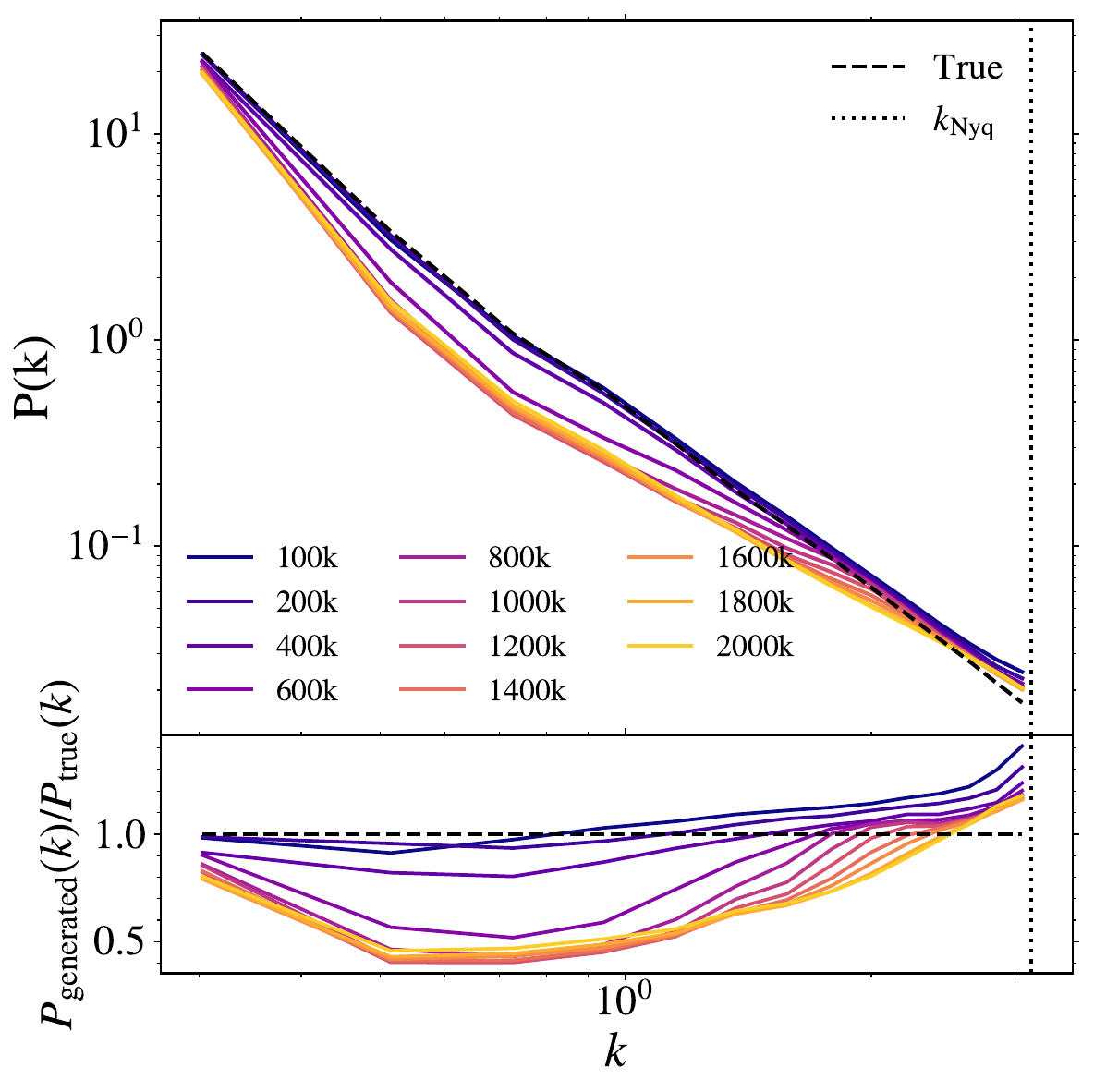}}
        \\[0.4em]
        \raisebox{1.30em}{\includegraphics[width=0.198\textwidth]{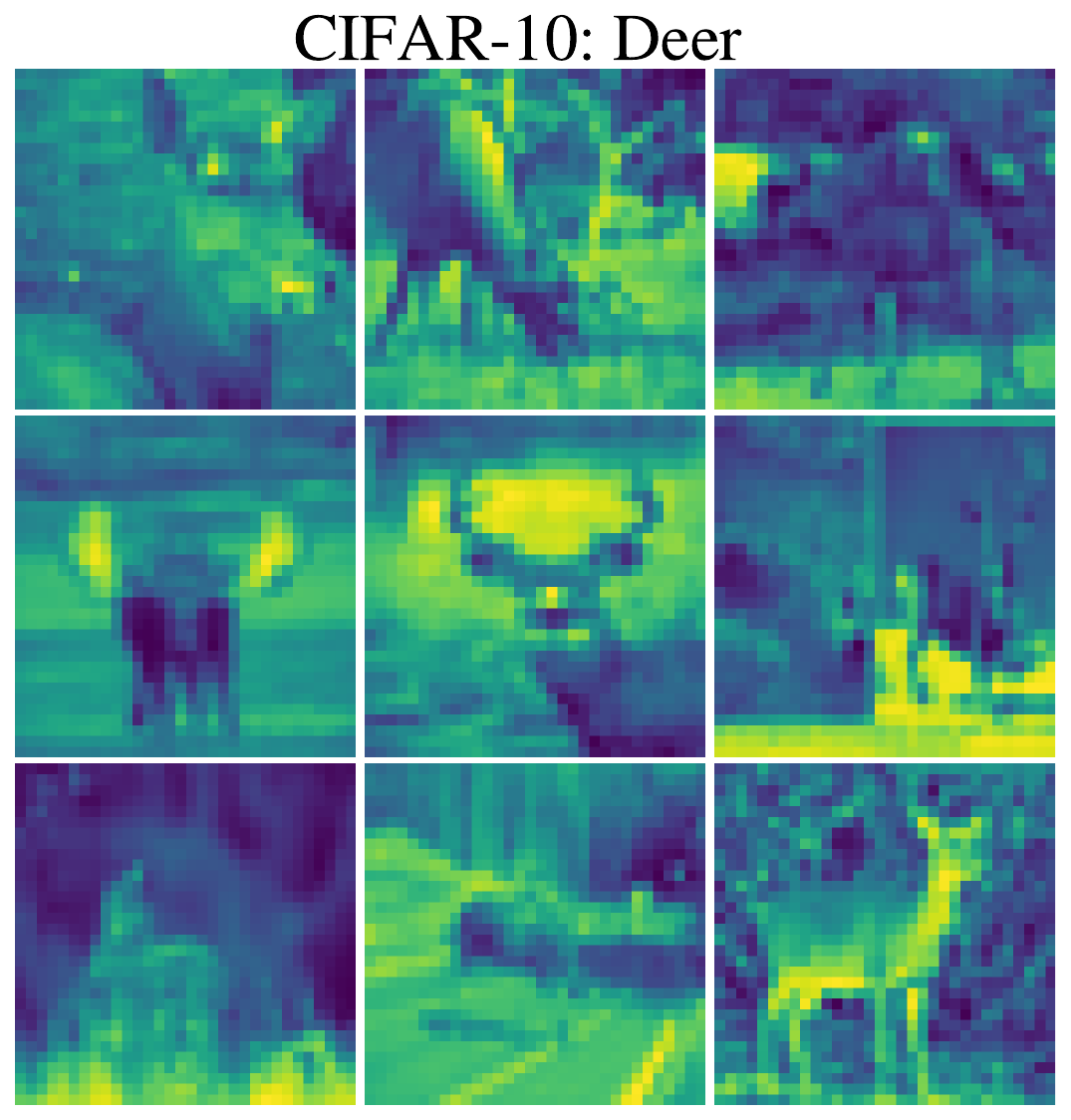}}
        \includegraphics[width=0.265\textwidth]{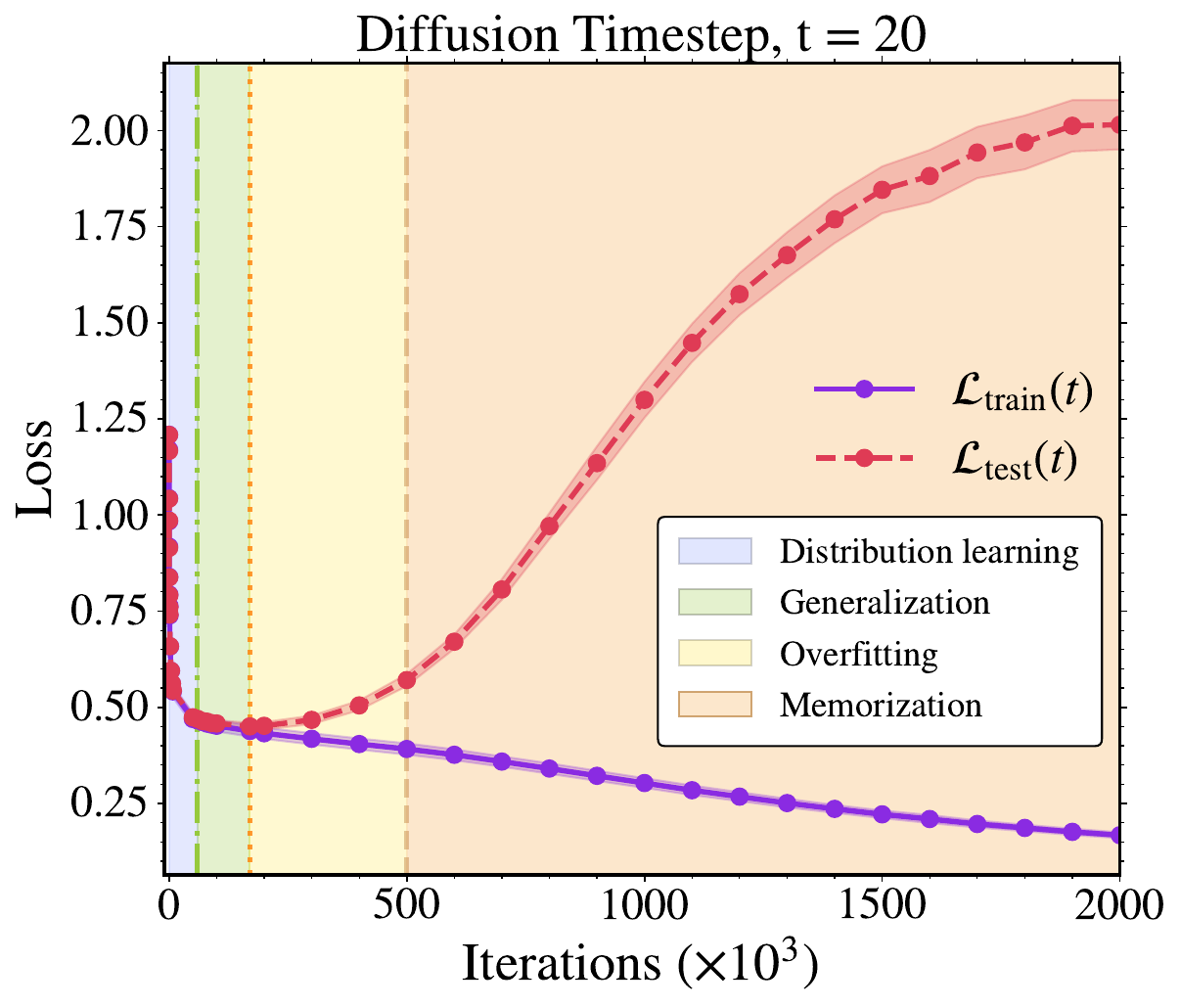}
        \includegraphics[width=0.299\textwidth]{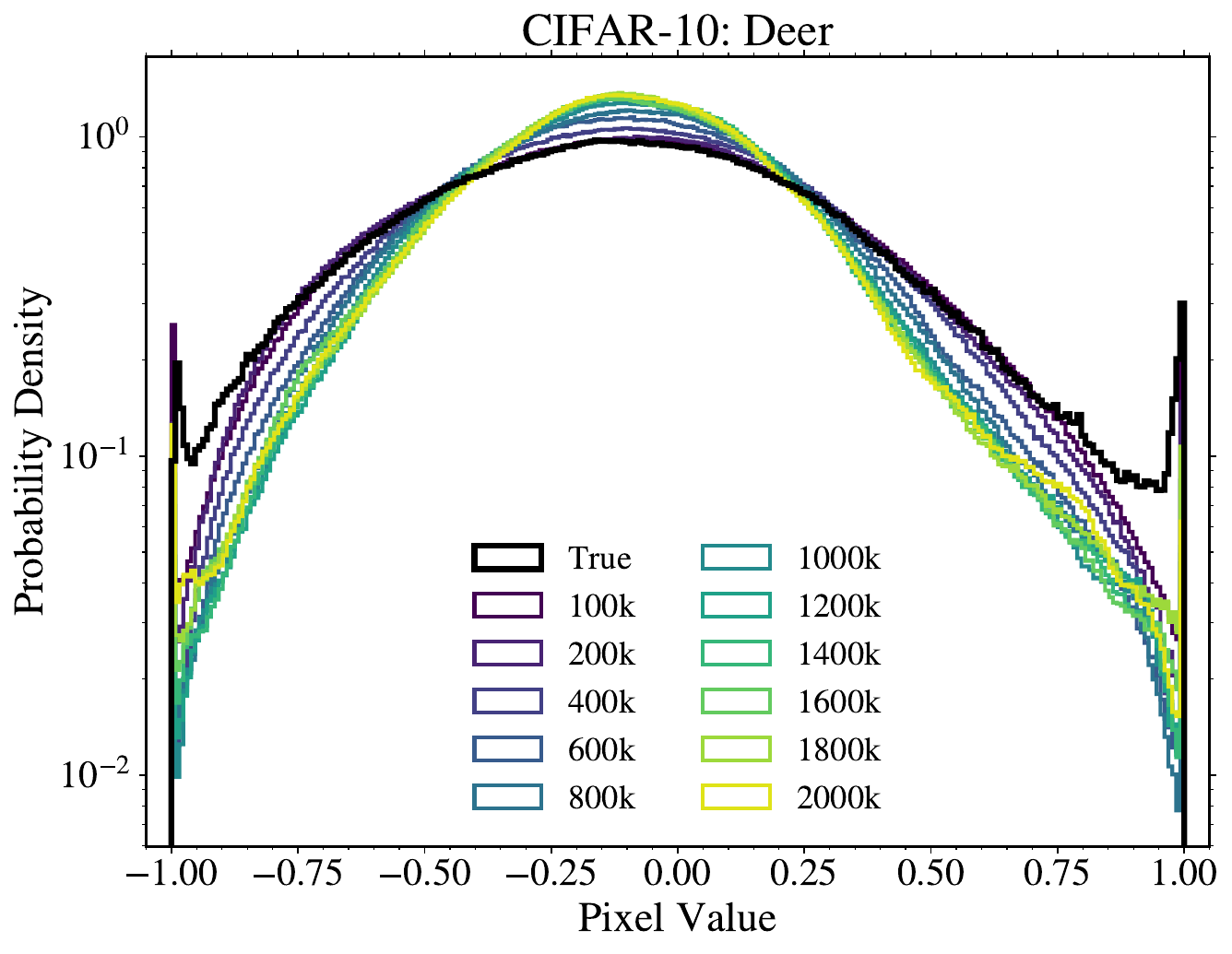}
        \raisebox{0.2em}{\includegraphics[width=0.220\textwidth]{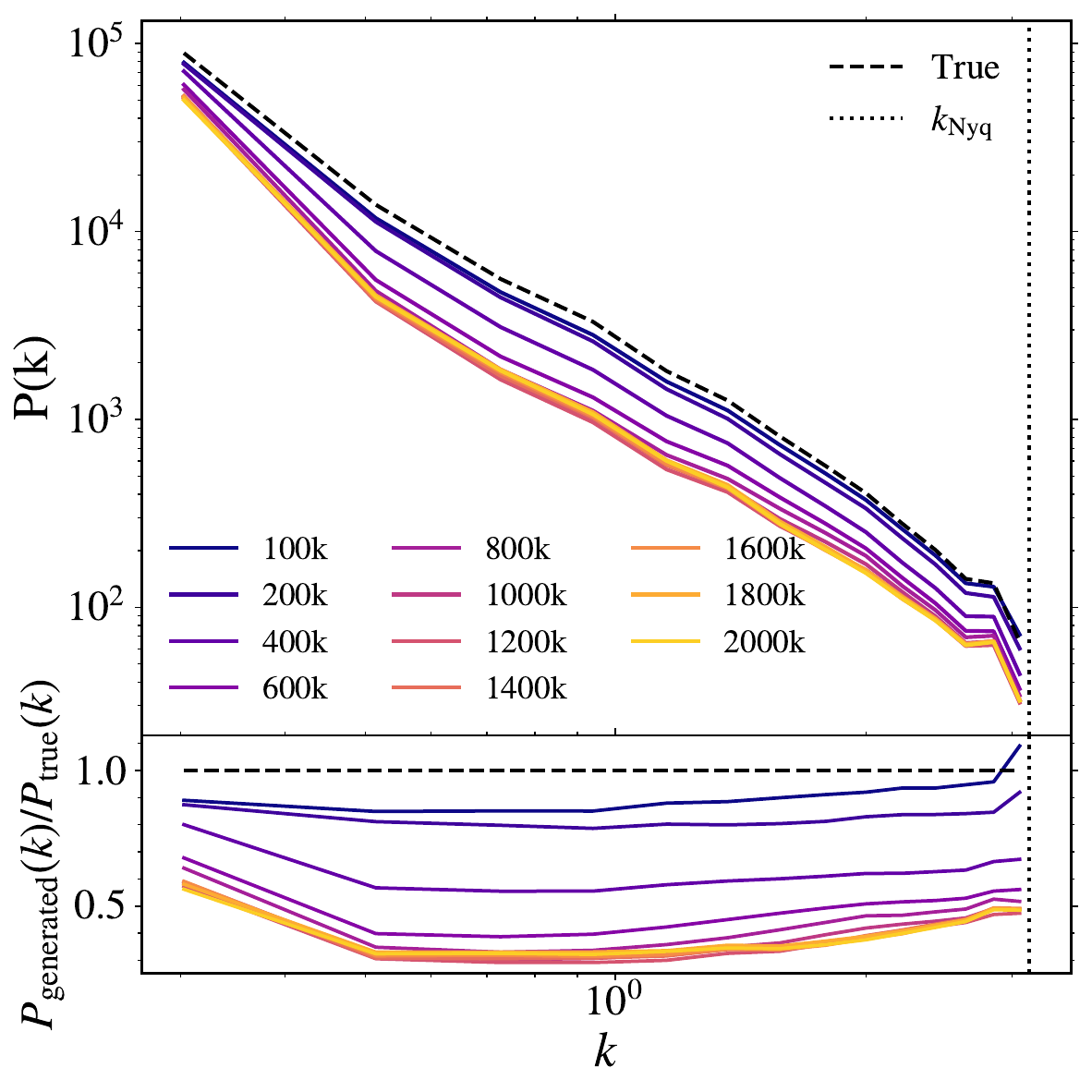}}
        \caption{\label{fig:multi_data_same_config}Training dataset types, their associated losses, one-point PDFs, and power spectra. From top to bottom, each row corresponds to a specific dataset: DM fields, MHD fields, Gaussian fields, and CIFAR-$10$ (deer class). First column: $3\times3$ grid of samples from each dataset. Second column: Corresponding $\mathcal{L}_{\mathrm{train}}(t)$ and $\mathcal{L}_{\mathrm{test}}(t)$ at $t=20$ across $2\times10^{6}$ iterations. Third column: One-point PDFs of training and generated samples across periodic model checkpoints. Fourth column: True and generated power spectra across the same checkpoints, with its lower panel displaying the generated-to-true power spectra ratios.}
        
    \end{figure*}

    \begin{figure*}[htbp]
        \centering
        \includegraphics[width=0.47\textwidth]{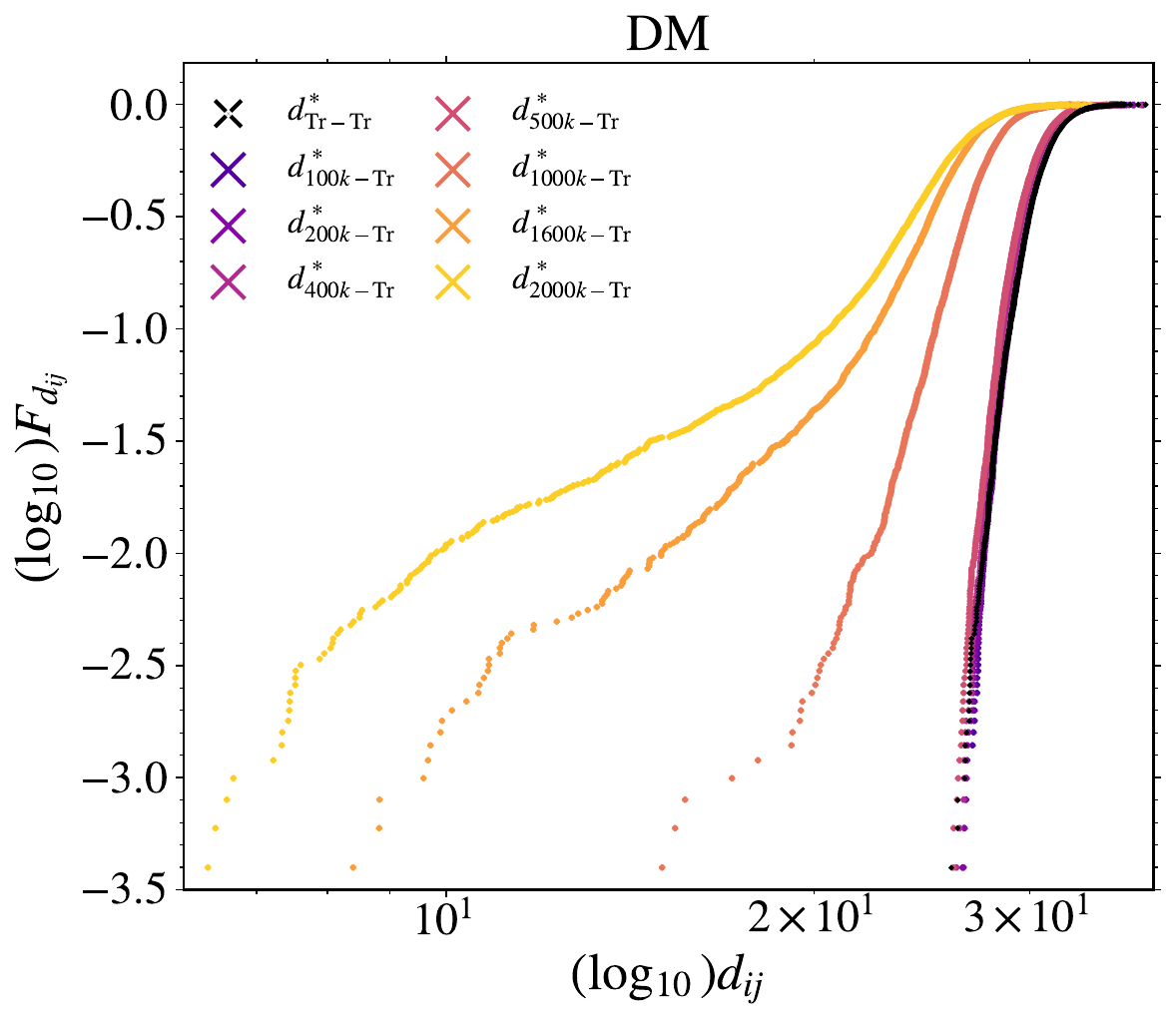}
        \includegraphics[width=0.47\textwidth]{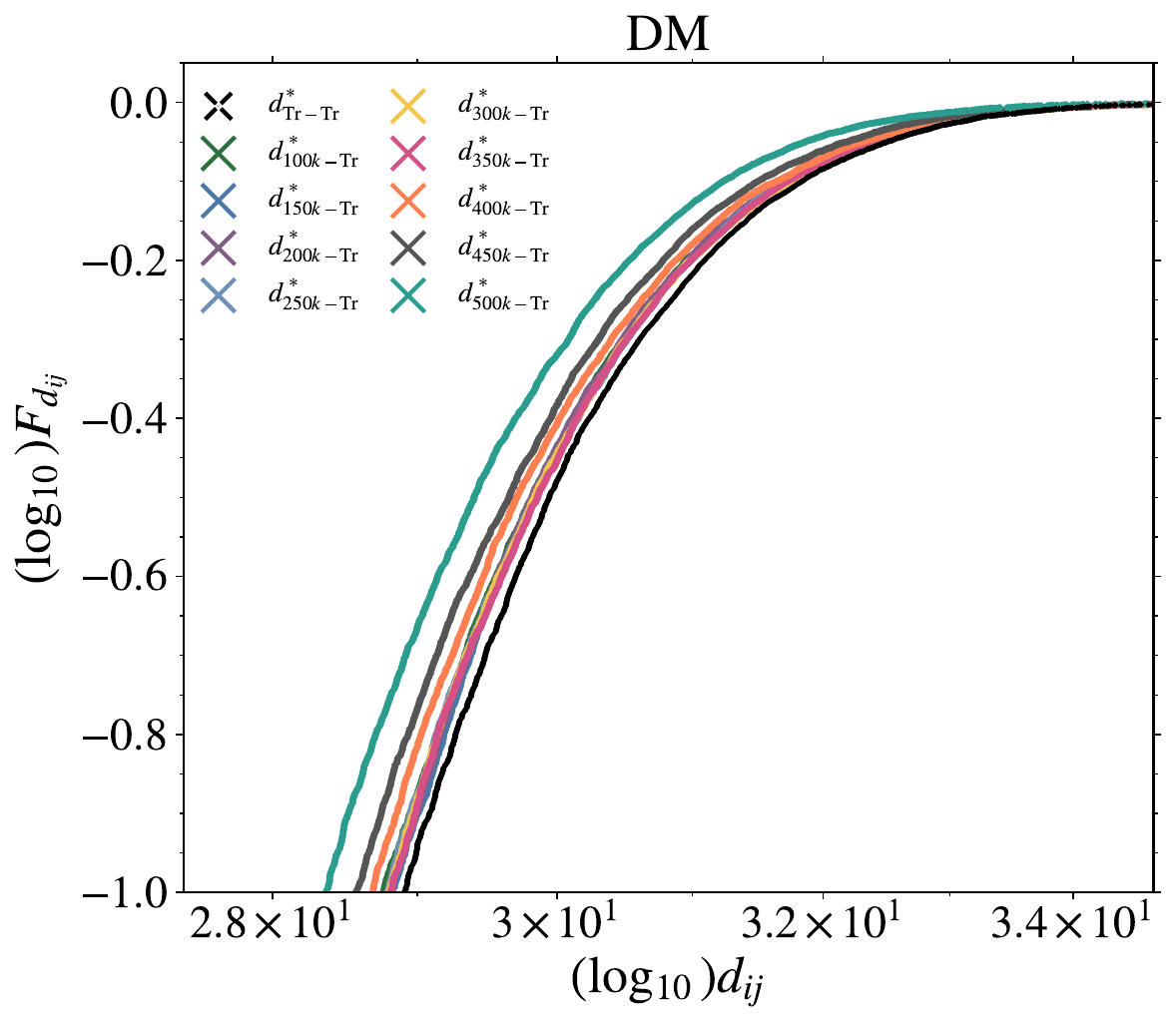}\\
        \includegraphics[width=0.47\textwidth]{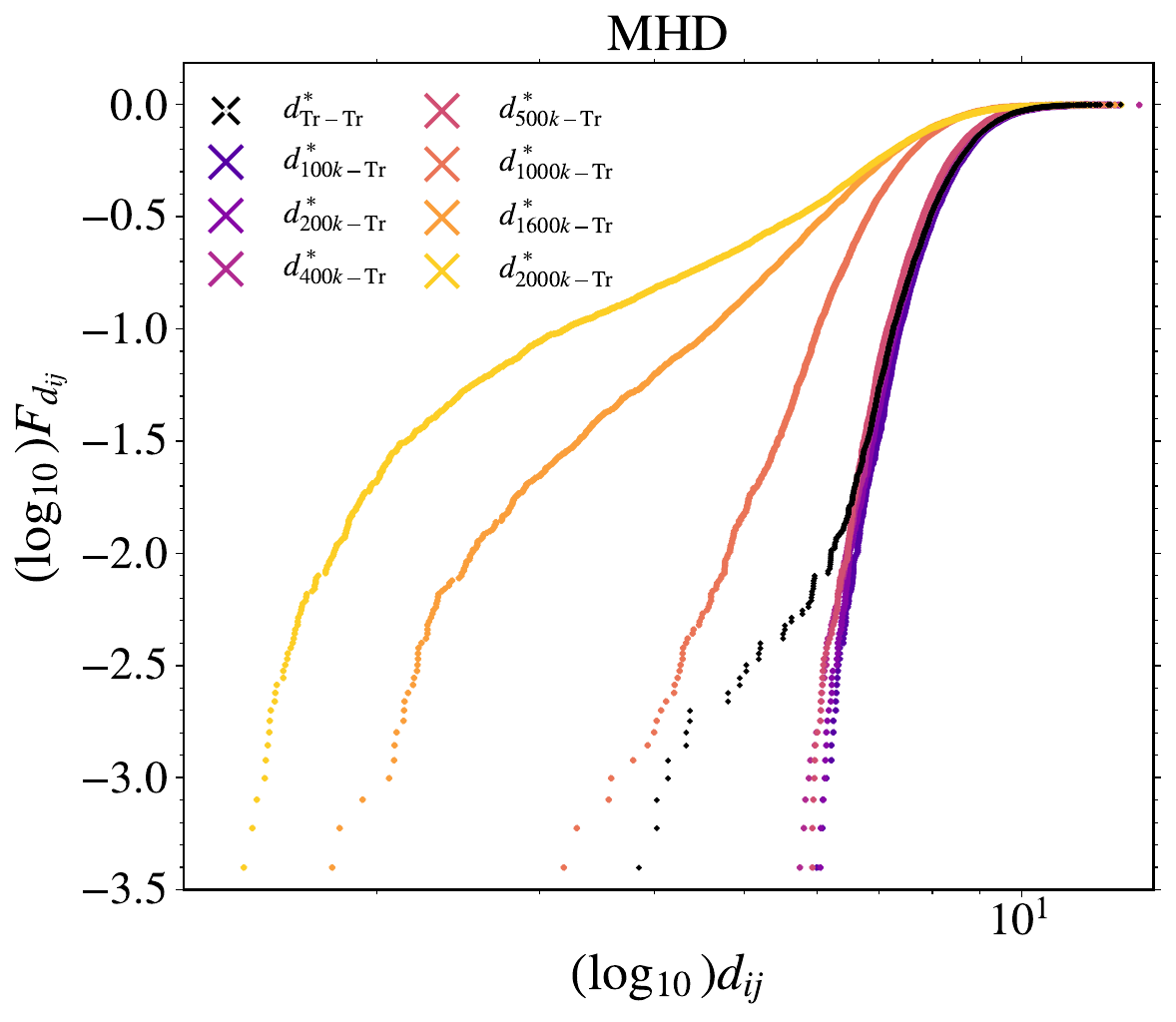}
        \includegraphics[width=0.47\textwidth]{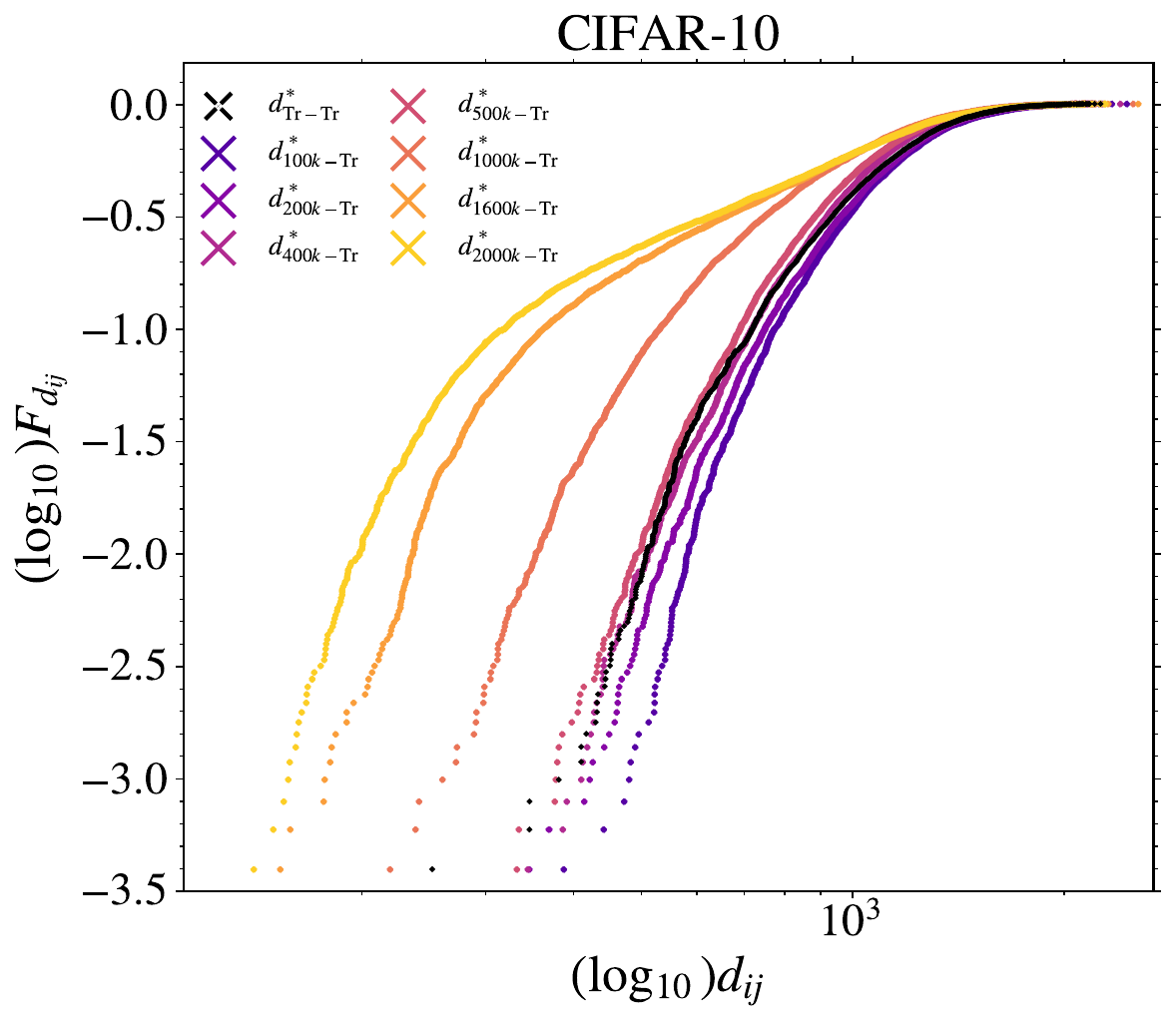}
        \caption{\label{fig:privet_f_mem_varying_datasets}PRIVET results for DM, MHD, and CIFAR-$10$, computed using $5000$ training and generated samples with the $P=41.5\mathrm{M}$ model configuration. Colored curves show the distribution of nearest neighbor distances between generated and training samples over training iterations, while the black curve shows the nearest neighbor distances within the training set, $d^{*}_{\mathrm{Tr-Tr}}$. Top row: DM fields (left) and a zoomed-in view of the DM results across $2\times10^{5} - 5\times10^{5}$ iterations at $5\times10^{4}$ iteration intervals, highlighting smaller deviations from the reference curve (right). Bottom: MHD fields (left) and CIFAR-$10$ (right).}
    \end{figure*}

    \begin{figure}[htbp]
        \centering
        \includegraphics[width=\columnwidth]{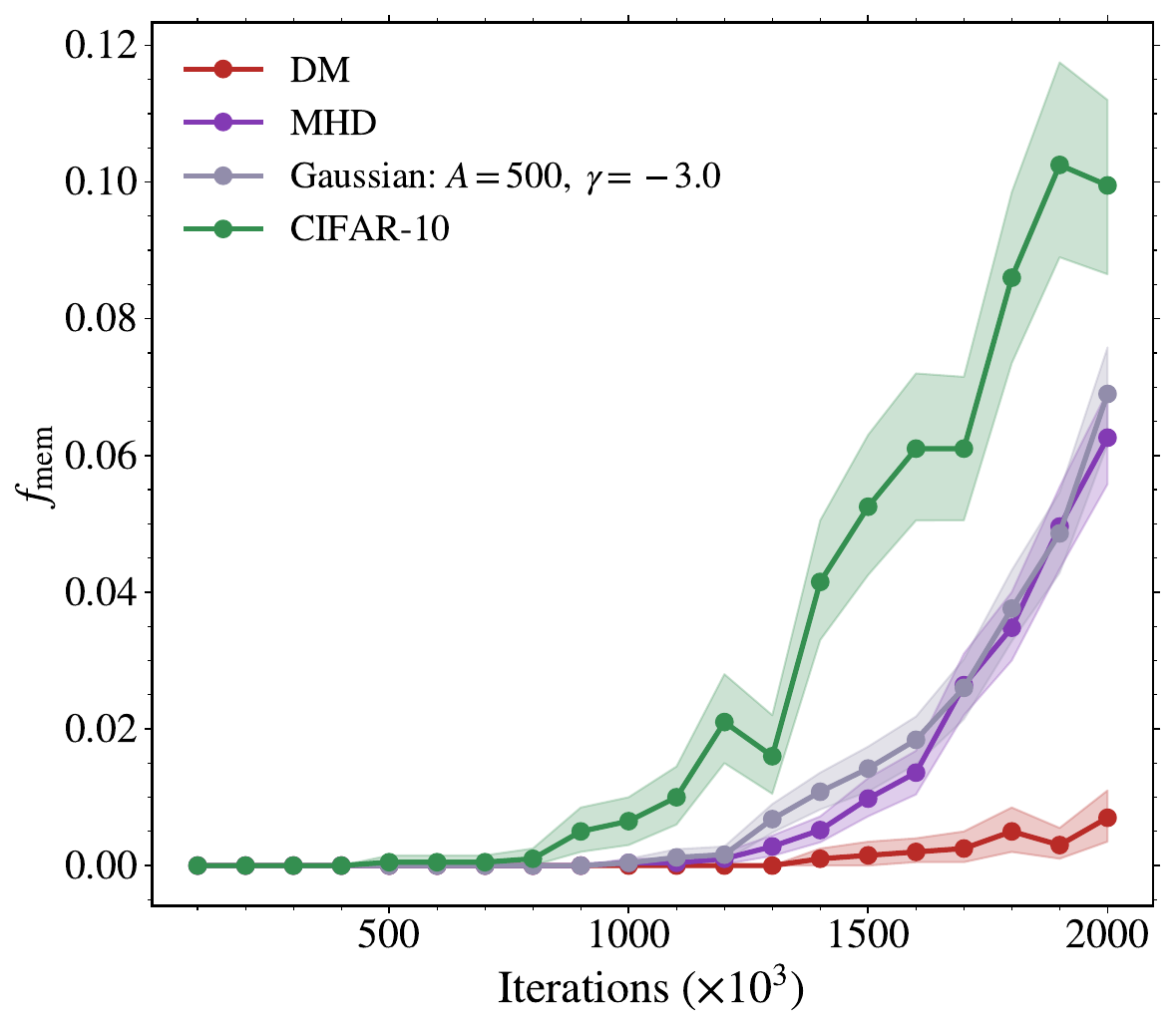}
        \caption{\label{fig:fmem_all_datasets} Memorization fractions, $f_{\mathrm{mem}}$, of the four dataset types: DM fields, MHD fields, Gaussian fields, and CIFAR-$10$. Shaded bands exhibiting $95\%$ confidence intervals computed from $1000$ bootstrap samples.}
    \end{figure}

    To investigate how training regimes of diffusion models are exhibited across different dataset types, we carry out training runs on $N=5000$ samples from each dataset: DM fields, MHD fields, Gaussian fields, and CIFAR-$10$, all under the same model configuration $P=41.5\mathrm{M}$ (see Sect.~\ref{sec_exp_setup}). Figure~\ref{fig:multi_data_same_config} illustrates the four datasets from top to bottom, each accompanied by a grid of training samples (first column), the resulting $\mathcal{L}_{\mathrm{train}}(t)$ and $\mathcal{L}_{\mathrm{test}}(t)$ at $t=20$ across training iterations (second column), and the one-point PDFs (third column) and power spectra (fourth column) of training and generated samples at periodic model checkpoints throughout training. A diffusion timestep of $t=20$ is selected as the characteristics in $\mathcal{L}_{\mathrm{train}}(t)$ and $\mathcal{L}_{\mathrm{test}}(t)$ that signal different training regimes, particularly overfitting and memorization, are much more prominent at very early timesteps, particularly below $t\lesssim400$. These regimes are also exhibited in the corresponding integrated losses of the aforementioned data types (see Fig.~\ref{fig:integrated_losses} of Appendix~\ref{app_ingegrated_loss}), however, to a much lesser extent. In particular, the differences in the onset of overfitting between datasets, based on the loss deviations, are harder to distinguish than in the losses at $t=20$.
    
    All four datasets demonstrate the same qualitative progression through the training regimes, as reflected in their training and test losses. Initially, both $\mathcal{L}_{\mathrm{train}}(t)$ and $\mathcal{L}_{\mathrm{test}}(t)$ concurrently decrease rapidly, corresponding to the distribution learning regime, which is followed by their progressive plateauing during generalization. This stage is then succeeded by the overfitting regime with extended training, where $\mathcal{L}_{\mathrm{test}}(t)$ increases, diverging from $\mathcal{L}_{\mathrm{train}}(t)$, which undergoes a secondary descent. With further training, the growth of $\mathcal{L}_{\mathrm{test}}(t)$ decelerates to approach a plateau. The regime of memorization occurs in the interval between the beginning of overfitting and the plateau of $\mathcal{L}_{\mathrm{test}}(t)$.
    
    The onset of overfitting and subsequent memorization differs considerably across datasets. Overfitting occurs earliest for CIFAR-$10$ at $\sim1.7\times10^{5}$ iterations, followed by Gaussian fields at $\sim2.3\times10^{5}$, MHD fields at $\sim3.2\times10^{5}$, and DM fields at $\sim4.1\times10^{5}$ iterations. This order is further supported by the PRIVET results for DM fields, MHD fields, and CIFAR-$10$, shown in Fig.~\ref{fig:privet_f_mem_varying_datasets}. At early iterations, the distances between training samples and their nearest generated samples (colored curves) closely follow the nearest-neighbor distances within the training set, $d^{*}_{\mathrm{Tr-Tr}}$ (black curves), particularly for DM and MHD fields. However, for CIFAR-$10$, the corresponding distances are larger, likely reflecting the poor fidelity of generated samples at early iterations. For DM and MHD fields, the curves then gradually shift toward smaller distances than $d^{*}_{\mathrm{Tr-Tr}}$. The zoomed-in DM panel (top right) reveals that a small leftward offset of the generated curves relative to the reference curve is already present at very early training time up to $\sim3.5\times10^{5}$ iterations, but remains approximately constant over this range. From $\sim4\times10^{5}$ iterations onward, the curves shift progressively toward smaller distances just before $4.1\times10^{5}$ iterations, the point at which the the onset of overfitting is identified from the losses. This indicates the emergence of a bias toward training samples even before the test loss reaches its minimum, potentially reflecting the biased generalization phase described in \citep{garnierbrun2026biasedgeneralizationdiffusionmodels}. A similar trend is observed for MHD fields, with the shift becoming more pronounced beyond $\sim3\times10^{5}$ iterations (see Fig.~\ref{fig:privet_zooms} of Appendix~\ref{app_privet_zooms}). Overall, the PRIVET results are broadly consistent with the order of overfitting discerned in Fig.~\ref{fig:multi_data_same_config}. However, for CIFAR-$10$, this shift appears at $\sim2.5\times10^{5}$ iterations (see Fig.~\ref{fig:privet_zooms} of Appendix~\ref{app_privet_zooms}), substantially after its loss deviation. For all datasets, the shift accelerates toward the end of training, reflecting the model's growing degree of memorization, which is quantified directly by $f_{\mathrm{mem}}$ (see Fig.~\ref{fig:fmem_all_datasets}). Memorization occurs earliest for CIFAR-$10$, reaching $f_{\mathrm{mem}}\approx10\%$ by the end of its run, followed by both MHD and Gaussian fields, with the latter displaying a slightly higher memorization fraction than MHD fields. Finally, DM fields exhibit the lowest degree of memorization, with only $0.7\%$ of their generated samples being memorized. 
    
    Since the model configuration, hyperparameters, sample resolution, and dataset size are held fixed across all four runs, these differences suggest that they arise from the intrinsic characteristics of the datasets. In particular, the increasing delay in the onset of overfitting and subsequent memorization going from natural image data (CIFAR-$10$) to physical fields (DM) is consistent with an increasing level of data complexity, allowing the model to remain in the generalization regime for longer (see Sects.~\ref{sec_intrinsic_dim} and \ref{sec_data_comp} for further details). 
    
    The order of the onset of overfitting across datasets is also reflected in the one-point PDFs and power spectra of generated samples (third and fourth column of Fig.~\ref{fig:multi_data_same_config}, respectively). In all four cases, the generated PDFs initially closely match the training distribution, but narrow progressively beyond the overfitting regime, indicating a reduced variance of generated pixel values. For CIFAR-$10$, Gaussian, and MHD fields, which exhibit significant memorization by the end of their training, the generated PDFs begins to broaden again, gradually moving back toward the training distribution. Similarly, the deviation in generated power spectra amplitude (lower panels of rightmost plots) reaches its largest magnitude earliest for CIFAR-$10$, followed by Gaussian, MHD, and DM fields. This deviation is reflected in the visual quality of generated samples, which become increasingly noisy and less similar to the training data. For CIFAR-$10$, Gaussian, and MHD fields, the deviation subsequently decreases at late training times, indicating that generated samples begin to recover the two-point statistics of the training data, consistent with generated samples reproducing or closely resembling individual training samples during memorization.

    \begin{figure*}[htbp]
        \centering
        \includegraphics[width=0.48\linewidth]{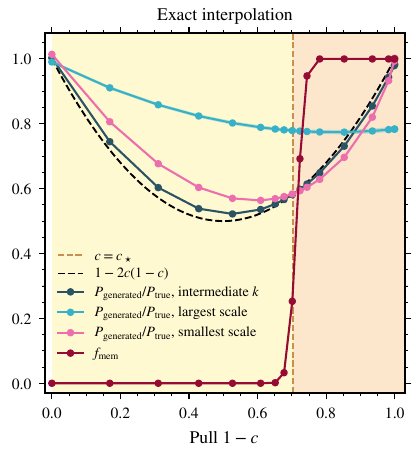}\includegraphics[width=0.48\linewidth]{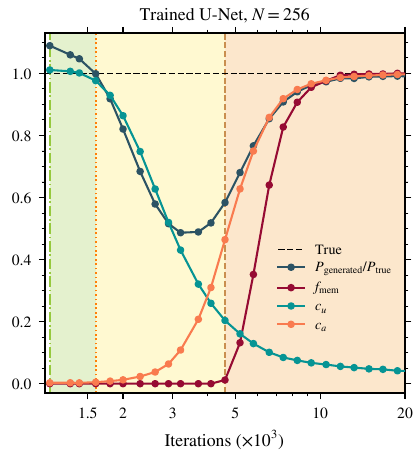}
        \caption{\label{fig:pull} Power deficit from a partial pull, with the regimes of Fig.~\ref{fig:multi_data_same_config} shaded. Left:~Exact interpolation for $32\times32$ Gaussian fields, $N=1000$ and $l=100$: generated power relative to the true one at intermediate scales ($0.25\leq k/k_{\mathrm{Nyq}}\leq0.63$) and on the largest scale, and $f_{\mathrm{mem}}$, against the pull $1-c$ of Eq.~(\ref{eq:pull}). The black dashed line is Eq.~(\ref{eq:power}) with $C=0$ and $P_a=P_u$, the vertical line marks the threshold $c=c_\star$, and the memorization shading $c<c_\star$. Right:~U-Net trained on $256$ Gaussian fields: power at the same intermediate scales, $f_{\mathrm{mem}}$, and coefficients $c_u$ and $c_a$ at the same scales. As in Fig.~\ref{fig:multi_data_same_config}, overfitting starts at the minimum of $\mathcal{L}_{\mathrm{test}}(t=20)$ and memorization when a first sample is classified as memorized.}
    \end{figure*}
    
    \subsection{Origin of the power deficit in the overfitting regime}
    In the generalization regime, the generated power agrees closely with the true spectrum. With further training, it falls below the true spectrum over a broad range of scales while $f_{\mathrm{mem}}$ remains small (Figs.~\ref{fig:multi_data_same_config} and \ref{fig:fmem_all_datasets}). For all our datasets, this power deficit has the same \emph{bowl} : it is deepest at intermediate scales and smaller on both the largest and smallest ones. Related changes in fidelity have been seen during training on images \citep{marion2026understandingdiffusionmodelsrequires} and across training-set sizes for cosmological fields \citep{pan2026probingcosmologydiffusionmodels}. We argue that the last reverse steps of an overfitting diffusion model pull each generated sample toward a training sample without reproducing it exactly, and that this partial pull causes the features we observe.

    \paragraph*{Partial pull toward the training data.} At a diffusion timestep $t$, the network $\boldsymbol{\epsilon}_{\theta}$ of Eq.~(\ref{eq:discrete_rp}) estimates the score $\nabla_{\mathbf{x}}\log p_t(\mathbf{x})$ of the noised data through $\mathbf{s}_{\theta}=-\boldsymbol{\epsilon}_{\theta}/\sqrt{1-\bar{\alpha}_t}$. On $N$ training samples $\mathbf{a}^{\mu}$, the loss of Eq.~(\ref{eq:loss_mse}) is minimized by the empirical score of a Gaussian mixture centered on the rescaled training samples \citep{Biroli2024Dynamical},
    \begin{align}
        \mathbf{s}_{\mathrm{emp}}&=\sum_{\mu=1}^{N}w_{\mu}\,\frac{\sqrt{\bar{\alpha}_t}\,\mathbf{a}^{\mu}-\mathbf{x}}{1-\bar{\alpha}_t}, \label{eq:semp}\\
        w_{\mu}&\propto\exp\!\left[-\frac{\lVert\mathbf{x}-\sqrt{\bar{\alpha}_t}\,\mathbf{a}^{\mu}\rVert_2^2}{2(1-\bar{\alpha}_t)}\right]. \nonumber
    \end{align}
    At low noise, one $w_{\mu}$ dominates, and the score is a force field with a stiffness $1/(1-\bar{\alpha}_t)$ pulling the generated sample toward its nearest training sample. Motivated by the overfitting of the score at low noise, we consider a simple score model
    \begin{equation}
        \mathbf{s}_{\eta}=(1-\eta)\,\mathbf{s}_{\mathrm{pop}}+\eta\,\mathbf{s}_{\mathrm{emp}},\qquad 0\leq\eta\leq1,
        \label{eq:mix}
    \end{equation}
    for the last $l$ reverse timesteps, and the population score (i.e., the perfect score that is here known analytically) $\mathbf{s}_{\mathrm{pop}}=\nabla_{\mathbf{x}}\log p_t$ for $t>l$. The weight $\eta$ directly controls the degree of overfitting: increasing it lowers $\mathcal{L}_{\mathrm{train}}(t)$ and raises the population loss, of which $\mathcal{L}_{\mathrm{test}}(t)$ is an estimate, at $t\leq l$.

    Written with the score, the reverse step of Eq.~(\ref{eq:discrete_rp}) reads $\mathbf{x}_{t-1}=(\mathbf{x}_t+\beta_t\mathbf{s}_{\theta})/\sqrt{1-\beta_t}+\sqrt{\beta_t}\,\boldsymbol{\epsilon}_t$. Its empirical part moves the rescaled state $\mathbf{y}_t=\mathbf{x}_t/\sqrt{\bar{\alpha}_t}$ a fraction $\eta h_t$ of the way toward the nearest training sample $\mathbf{a}\equiv\mathbf{a}^{\mu_1}$, with $h_t=\beta_t/(1-\bar{\alpha}_t)$, while the population part barely moves modes whose power exceeds the noise. If $\mathbf{a}$ stays the same during the last $l$ steps, the generated sample is approximately
    \begin{equation}
        \mathbf{x}\simeq c\,\mathbf{u}+(1-c)\,\mathbf{a},\qquad c=\prod_{t=1}^{l}(1-\eta h_t),
        \label{eq:pull}
    \end{equation}
    where $\mathbf{u}$ is the sample generated by $\mathbf{s}_{\mathrm{pop}}$ from the same initial state and reverse noises $\boldsymbol{\epsilon}_t$. The factors $1-\eta h_t$ multiply over the last $l$ steps, so $c$ decreases exponentially with $\eta$, such that even a small weight on the empirical score produces a strong pull of the generated sample (e.g.,\ $1-c=0.53$ for $\eta=0.1$ at $l=100$ with the schedule of the experiments from Table~\ref{tab:fixed_arc}).

    \paragraph*{Power deficit.} For each nonzero Fourier mode $\mathbf{k}$, let $P_u$ and $P_a$ be the powers of $\mathbf{u}$ and $\mathbf{a}$, and $C=\mathrm{Re}\langle\tilde{u}\tilde{a}^{*}\rangle$ their cross-power. Equation~(\ref{eq:pull}) gives
    \begin{equation}
        P_{\mathrm{generated}}=c^2P_u+(1-c)^2P_a+2c(1-c)\,C.
        \label{eq:power}
    \end{equation}
    Since $C\leq\sqrt{P_uP_a}$, Eq.~(\ref{eq:power}) gives $P_{\mathrm{generated}}\leq\big(c\sqrt{P_u}+(1-c)\sqrt{P_a}\big)^2$, which is bounded by $\max(P_u, P_a)$. Averaging two samples keeps what they share and partially cancels where they differ, so the pull produces a \emph{deficit} and never an excess, as we observe in all datasets of Fig.~\ref{fig:multi_data_same_config}.
    On decorrelated ($C=0$) modes with the same power ($P_u\approx P_a$), $P_{\mathrm{generated}}/P_u=1-2c(1-c)$, with a minimum of $1/2$ at $c=1/2$. For spectra decreasing with $k$, such as those considered in this paper, the nearest training sample $\mathbf{a}$ is selected mainly on the modes of largest power, i.e.\ on the largest scales. It therefore shares them with $\mathbf{u}$ ($C\approx P_u$), and they lose little power (cyan curve in the left panel of Fig.~\ref{fig:pull}). On the other side, the smallest scales are still dominated by noise when the pull starts: they form only during the last diffusion steps and are pulled over fewer steps, so they should be less affected (pink curve). The deficit is therefore largest at intermediate scales (dark blue curve), which gives the bowl  observed in the trained networks for intermediate pull strengths. Both effects are stronger for steeper spectra, which concentrate the power on fewer large-scale modes.

    \paragraph*{Deficit before memorization.} By Eq.~(\ref{eq:pull}), the distance to the nearest training sample is $d_1=c\,\lVert\mathbf{u}-\mathbf{a}\rVert_2$, whereas the distance $d_2$ to the second-nearest one, $\mathbf{a}^{\mu_2}$, changes much less. In high dimensions, $\mathbf{u}$, $\mathbf{a}$, and $\mathbf{a}^{\mu_2}$ are nearly equidistant, giving $d_1/d_2=c/(1-c+c^2)^{1/2}$. The ratio criterion of Eq.~(\ref{eq:mem_inequality}), $d_1/d_2<\lambda=1/3$, then classifies a sample as memorized only once $c<c_\star\approx0.30$.
    The power minimum, at $c=1/2$, is thus reached by samples that the criterion still counts as novel. For $c_\star<c<1$, the samples are counted as novel while their statistics are biased: this is the \emph{overfitting regime}, which $f_{\mathrm{mem}}$ cannot detect but the spectrum can. The power returns to $P_a$ only as $c\to0$, as we observe in our long-time trainings. Left panel of Fig.~\ref{fig:pull} shows $f_{\mathrm{mem}}$ jumping from 0 to 1 at $c\approx c_\star$ as the pull $1-c$ (or equivalently $\eta$) increases, while the deficit develops in the regime where $f_{\mathrm{mem}}=0$.

    \paragraph*{Comparison with a trained network.} We train a small U-Net on $N=256$ Gaussian fields of size $16\times16$ with $P(k)\propto k^{-3}$, as the Gaussian fields of Sect.~\ref{sec_exp_setup}, and display the generated-to-true power spectrum ratio at intermediate $k$ in dark blue in the right panel of Fig.~\ref{fig:pull}. Its power reaches a minimum before the first memorized sample, and the deficit has the  predicted above.
    We test Eq.~(\ref{eq:pull}) by fitting the generated samples as $\mathbf{x}=c_u\mathbf{u}+c_a\mathbf{a}+\mathbf{r}$, with coefficients common to all samples, $\mathbf{a}$ being the nearest training sample of each generated one (up to a translation), and $\mathbf{u}$ being the sample generated by the exact population score from the same initial state and reverse noises. In the generalization regime, $c_u\approx1$ and $c_a\approx0$. During overfitting, $c_u$ falls and $c_a$ grows. They cross shortly after the power minimum and before the first memorized sample; $c_a$ then tends to 1 as the samples become copies and the power recovers. The fit is nearly exact at both ends, where the residual carries a few percent of the power. At the power minimum, however, $c_u+c_a=0.52$ and the residual carries $67\%$ of the power. Part of the missing weight is spread over other nearby training samples with small individual weights, which condense onto a single one as memorization sets in, but even 128 of them leave $61\%$ of the power unexplained, so the generated samples are not fully described by a pull toward a few training samples in this regime.

    \subsection{\label{sec_data_comp}Data complexity}
    \begin{figure}[htbp]
        \centering
        \includegraphics[width=\columnwidth]{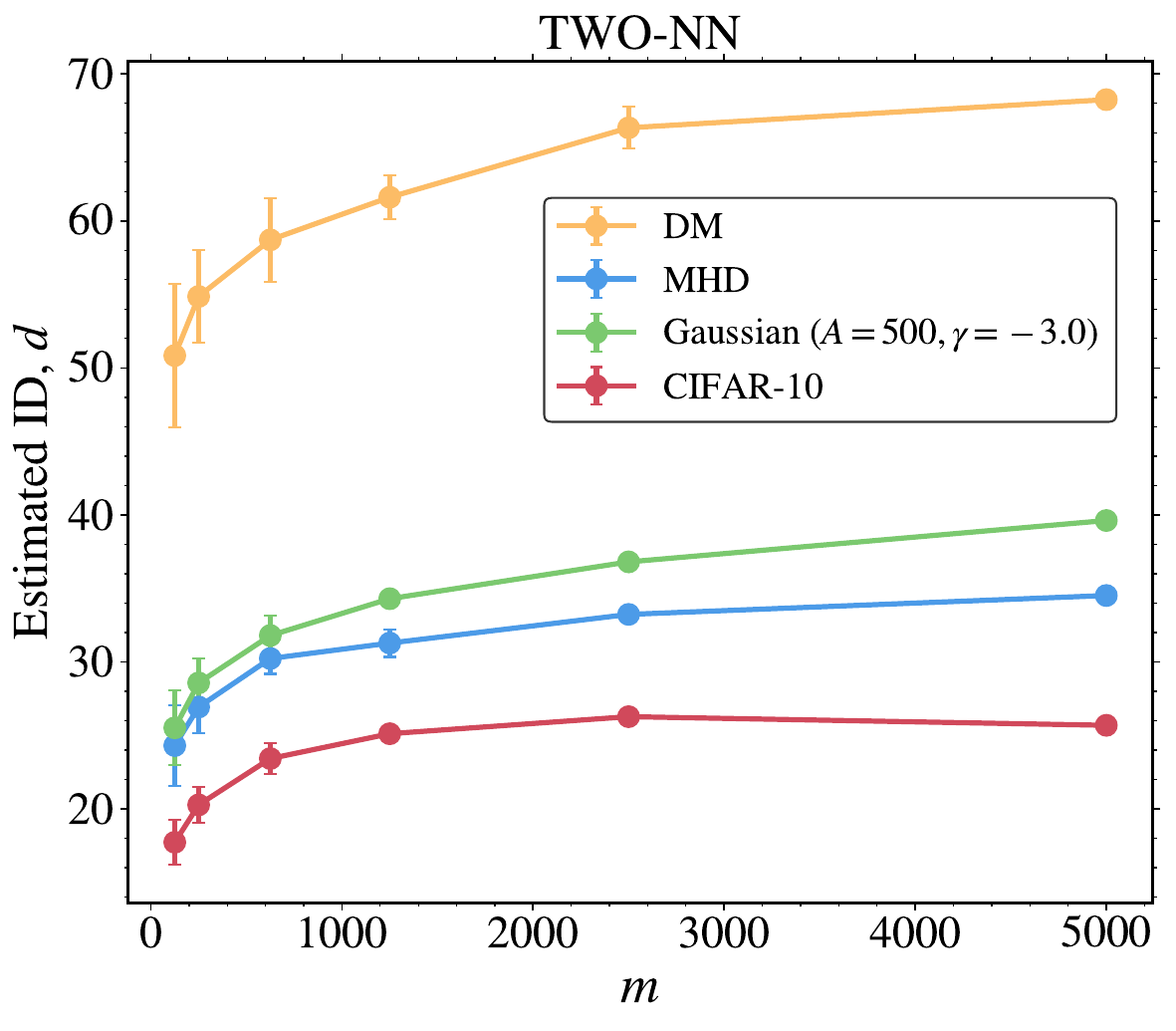}
        \caption{\label{fig:corr_mle_two_nn}ID estimates for each dataset type: DM fields, MHD fields, Gaussian fields, and CIFAR-$10$, computed with TWO-NN as a function of subset size $m$, over the range $m=125$ to $m=N=5000$. Points show the mean estimate over subsets, with error bars representing their standard deviation.}
    \end{figure}
    
    To quantify the complexity of different dataset types, we estimate their intrinsic dimensions using the TWO-NN estimator (see Sect.~\ref{sec_intrinsic_dim}), shown in Fig.~\ref{fig:corr_mle_two_nn}. The ID is evaluated on random, non-overlapping subsets of $m$ samples, with $m$ ranging from $m=125$ to $m=N=5000$ and the number of subsets naturally decreasing with increasing $m$. The points indicate the mean estimate over all subsets for a given $m$, with error bars representing their standard deviation. For each case, the estimated ID increases with $m$, or equivalently, toward smaller scales. The TWO-NN estimates plateau or begin to approach a plateau at high $m$, reaching $\sim25.7$, $\sim39.6$, $\sim34.5$, and $\sim68.2$ for CIFAR-$10$, Gaussian, MHD, and DM fields, respectively, with DM fields lying well above the other datasets. This supports an increasing data complexity going from natural image data to physics-based data, which is broadly consistent with the ordering of the onset of overfitting and subsequent memorization in Fig.~\ref{fig:multi_data_same_config}, with the exception of Gaussian and MHD fields. They have similar ID estimates, and although they reach memorization at nearly the same time with similar memorization fractions, Gaussian fields overfit earlier despite a slightly higher estimated ID. CIFAR-$10$ reaches overfitting and memorization the earliest, while DM fields enter these regimes the latest. Overall, this suggests that, under a fixed model configuration and dataset size, a higher ID of the training data, acting as a measure of their complexity, is associated with a delayed onset of overfitting and memorization.

    \section{\label{sec_impact_on_trans_regimes}Dominant factors impacting training regimes}
    We analyze the dominant factors that impact training regimes in which the model size and dataset size are varied independently. Additionally, we investigate the effect of applying data augmentation on these regimes.
        
    \subsection{\label{sec_varying_P}Impact of model size, $P$}

    \begin{figure*}[htbp]
        \centering
        \includegraphics[width=0.475\textwidth]{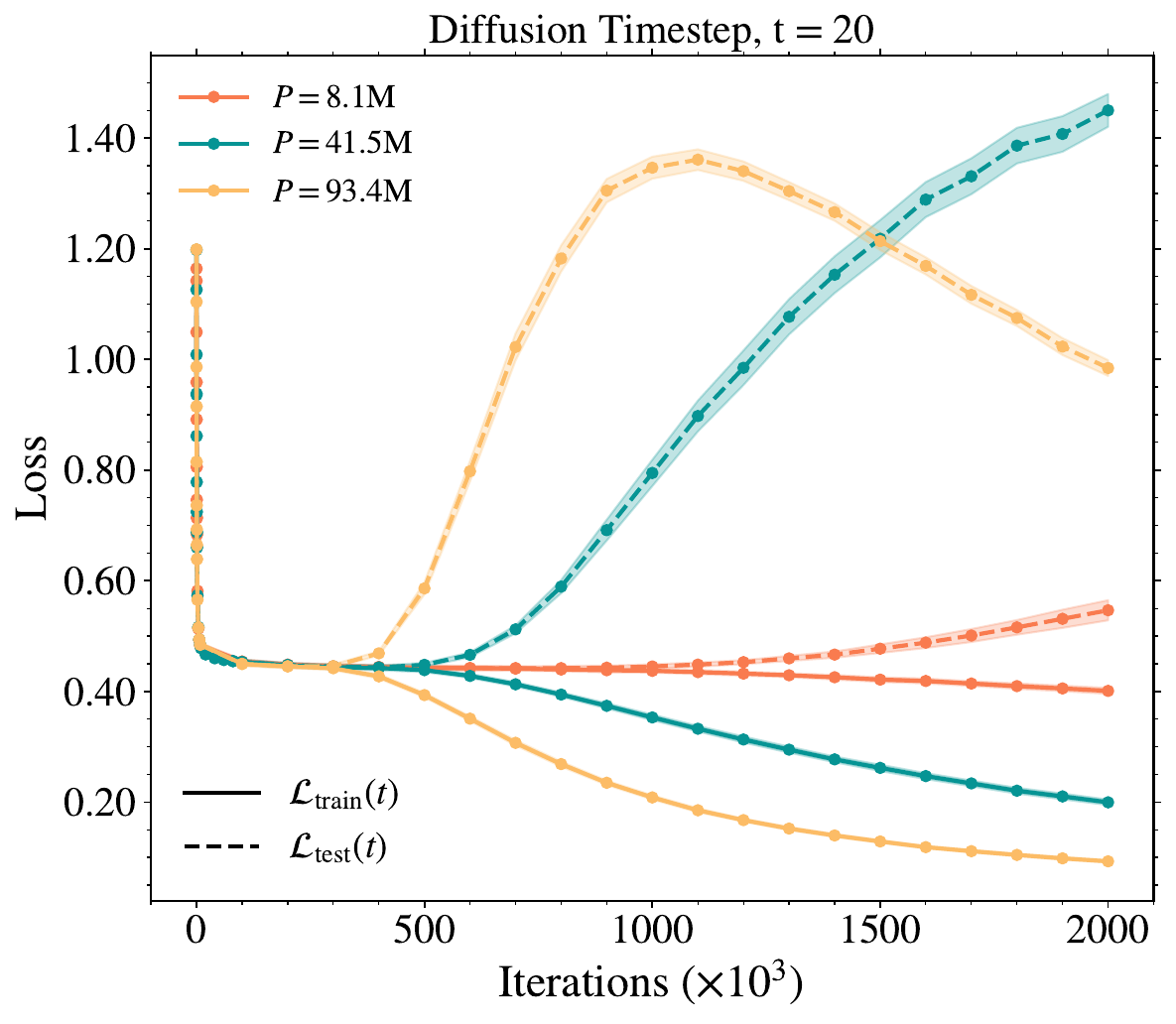}
        \includegraphics[width=0.5125\textwidth]{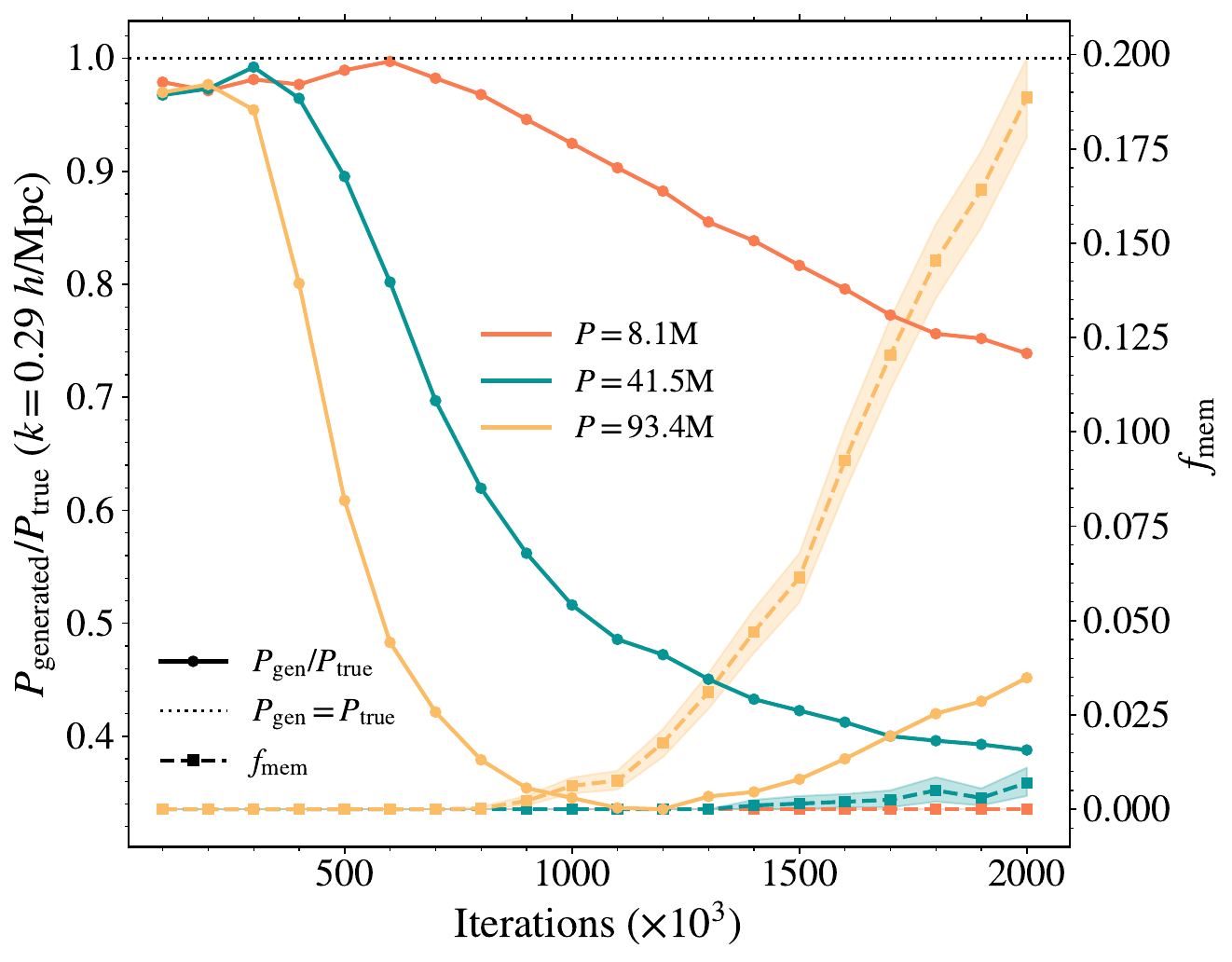}
        \caption{\label{fig:loss_fmem_mps_ratio_varying_P}Effect on training regimes of diffusion models with varying number of model parameters, $P$, across training iterations. Left: $\mathcal{L}_{\mathrm{train}}(t)$ and $\mathcal{L}_{\mathrm{test}}(t)$, with shaded bands representing the $1\sigma$ dispersion over batches of $50$ training and test samples. Right: $f_{\mathrm{mem}}$, with shaded bands displaying $95\%$ confidence intervals computed from $1000$ bootstrap samples, and the power spectrum amplitude ratio of generated and training DM density fields evaluated at $k=0.29~h/\mathrm{Mpc}$.}
    \end{figure*}

    We execute three training runs with model parameters $P\in\{8.1\mathrm{M}, 41.5\mathrm{M}, 93.4\mathrm{M}\}$, each trained on a fixed dataset of $N=5000$ DM field samples, to analyze the effect of model size on training trajectories. The left panel of Fig.~\ref{fig:loss_fmem_mps_ratio_varying_P} shows the impact of varying $P$ on the training (solid) and test (dashed) losses at $t=20$ across training iterations. The shaded bands represent the $1\sigma$ dispersion of the losses over batches of $50$ samples from the full training and test datasets. Evidently, the onset of overfitting is accelerated with increasing $P$ from $8.1\mathrm{M}$ to $93.4\mathrm{M}$, as indicated by the divergence of $\mathcal{L}_{\mathrm{train}}(t)$ and $\mathcal{L}_{\mathrm{test}}(t)$ shifting from $\sim6\times10^{5}$ iterations down to $\sim2.6\times10^{5}$ iterations, respectively. For the largest model, $\mathcal{L}_{\mathrm{test}}(t)$ plateaus and undergoes a second descent after $\sim10^{6}$ iterations, whereas the increase in $\mathcal{L}_{\mathrm{test}}(t)$ of the $P=41.5\mathrm{M}$ model slows down toward the end of its training. Finally, the smallest parameter model reaches overfitting much more gradually, exhibiting significantly lower $\mathcal{L}_{\mathrm{test}}(t)$ values in comparison.

    This is further reflected in the right panel of Fig.~\ref{fig:loss_fmem_mps_ratio_varying_P}, which shows both the memorization fraction, $f_{\mathrm{mem}}$, and the amplitude deviations of the power spectra between generated and training DM fields. The memorization fraction of the largest model begins to increase rapidly beyond $\sim8\times10^{5}$ iterations, before $\mathcal{L}_{\mathrm{test}}(t)$ reaches its plateau. In comparison, the $P=41.5\mathrm{M}$ model shows a minimal degree of memorization near the end of its run, whereas the $P=8.1\mathrm{M}$ model exhibits no memorization, consistent with their corresponding training and test loss behavior. The power spectra amplitude ratio is evaluated at $k=0.29~h/\mathrm{Mpc}$. This choice is due to the wavenumber bin falling within the range where generated DM fields exhibit the strongest amplitude deviations (see Fig.~\ref{fig:multi_data_same_config}). The iterations beyond which we observe an accelerating deviation, reflecting the beginning of overfitting, match with the initial point of divergence in the losses for each model case. The largest deviation in amplitude ($\sim66.5\%$) occurs for the $P=93.4\mathrm{M}$ model, which begins to fall back toward the true spectrum beyond $\sim1.2\times10^{6}$ iterations due to progressively increasing memorization. In comparison, generated samples for the $P=8.1\mathrm{M}$ model display the smallest amplitude deviations from the true spectrum.
        
    \subsection{\label{sec_varying_N}Impact of dataset size, $N$}

    \begin{figure*}[htbp]
        \centering
        \includegraphics[width=0.475\textwidth]{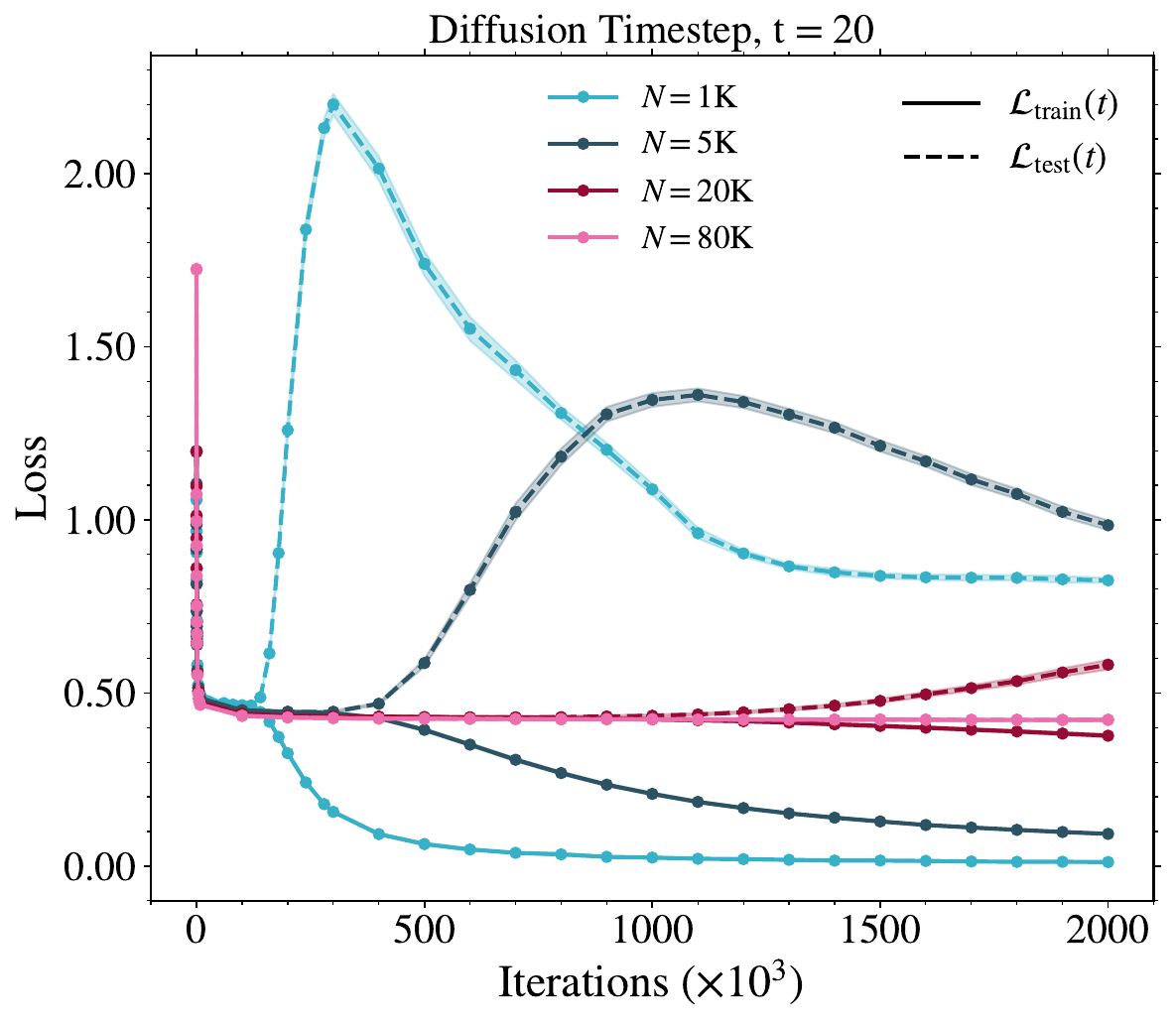}
        \includegraphics[width=0.5125\textwidth]{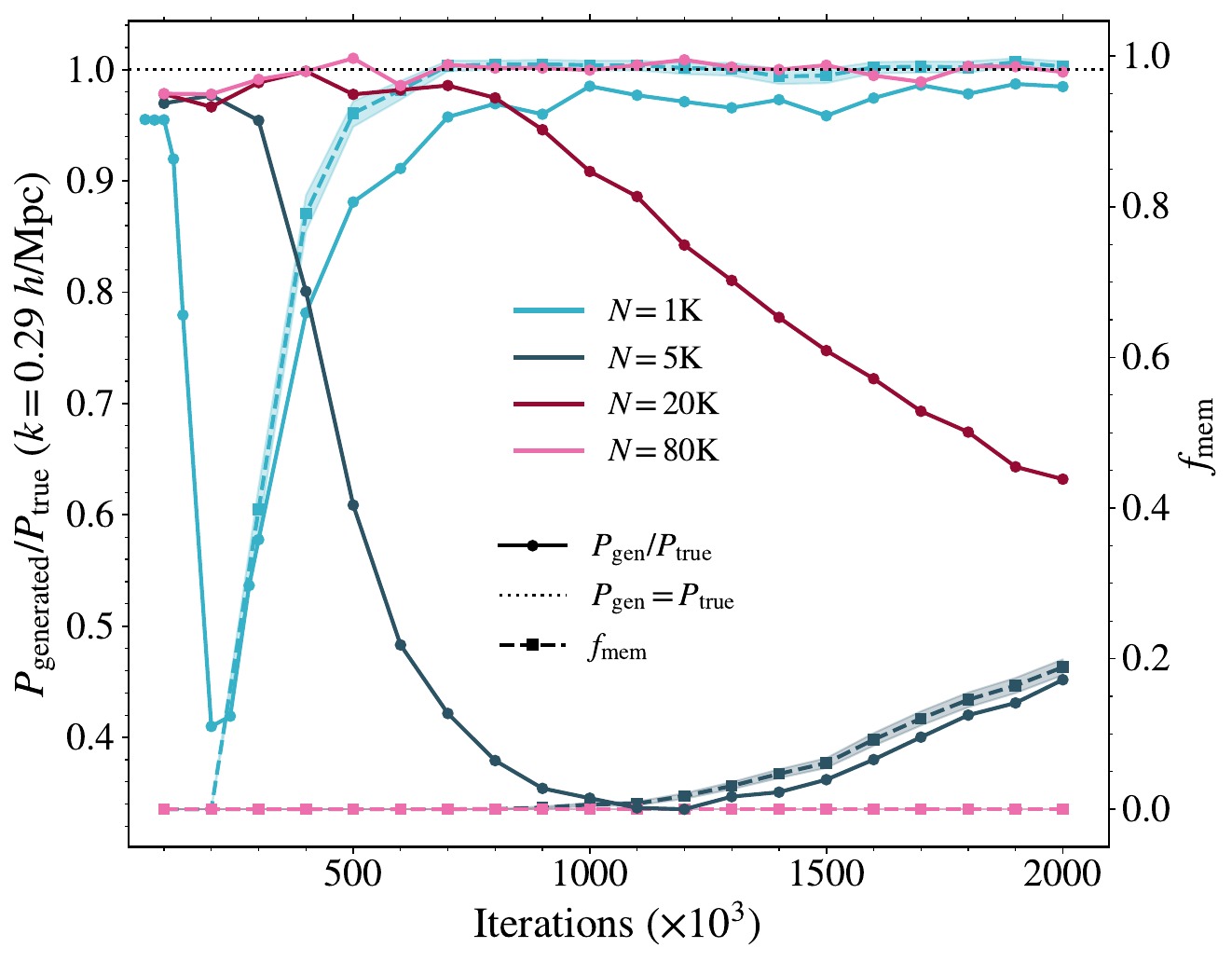}
        \caption{\label{fig:loss_fmem_mps_ratio_varying_N}Effect on training regimes of diffusion models with varying training dataset sizes, $N$, across training iterations. Left: $\mathcal{L}_{\mathrm{train}}(t)$ and $\mathcal{L}_{\mathrm{test}}(t)$, with shaded bands representing the $1\sigma$ dispersion over batches of $50$ training and test samples. Right: $f_{\mathrm{mem}}$, with shaded bands displaying $95\%$ confidence intervals computed from $1000$ bootstrap samples, and the power spectrum amplitude ratio of generated and training DM density fields evaluated at $k=0.29~h/\mathrm{Mpc}$.}
    \end{figure*}

    To investigate the impact of varying dataset sizes on the evolution of successive training regimes, we carry out four training runs with $N\in\{1000, 5000, 20\,000, 80\,000\}$ using the $P=93.4\mathrm{M}$ model configuration, with Fig.~\ref{fig:loss_fmem_mps_ratio_varying_N} displaying their results. Overfitting and the subsequent memorization occur considerably earlier as $N$ decreases, particularly for $N=1000$ and $N=5000$. For $N=20\,000$, overfitting begins much later beyond $\sim6\times10^{5}$ iterations, with a more gradual deviation in $\mathcal{L}_{\mathrm{test}}(t)$ from $\mathcal{L}_{\mathrm{train}}(t)$. In contrast, the $N=80\,000$ run shows no sign of overfitting throughout training. We note that $\mathcal{L}_{\mathrm{test}}(t)$ consistently remains above $\mathcal{L}_{\mathrm{train}}(t)$ throughout training in all cases.
    
    The right plot of Fig.~\ref{fig:loss_fmem_mps_ratio_varying_N} further demonstrates this trend, which shows both the memorization fraction and the power spectrum amplitude deviations between generated and DM training fields. For the $N=1000$ model, $f_{\mathrm{mem}}$ rapidly increases beyond $\sim2\times10^{5}$ iterations, approaching unity after $\sim7\times10^{5}$ iterations, indicating that almost all generated samples closely resemble samples from the training data. The $N=5000$ model exhibits signs of memorization after $\sim8\times10^{5}$ iterations, with $f_{\mathrm{mem}}\approx0.19$ by the end of its training. This trend is consistent with their corresponding test losses at $t=20$, with $\mathcal{L}_{\mathrm{test}}(t)$ for $N=1000$ beginning to decelerate in its increase as the model enters the memorization regime, reaching its peak at $\sim3\times10^{5}$, followed by a secondary descent, and then plateauing toward the end of its run. In comparison, as memorization is delayed for the $N=5000$ model, $\mathcal{L}_{\mathrm{test}}(t)$ begins to plateau at the end of its run. The remaining cases, $N=20\,000$ and $N=80\,000$, show no memorization, with $f_{\mathrm{mem}}=0$ throughout their runs. The power spectrum amplitude deviations, evaluated at $k=0.29~h/\mathrm{Mpc}$, exhibit a similar correspondence with the training and test losses. For $N=1000$, the deviation reaches $\sim59\%$ at $\sim2\times10^{5}$ iterations, before diminishing rapidly as $f_{\mathrm{mem}}$ increases, leading the generated amplitude to converge back toward the true amplitude. The $N=5000$ model displays a similar trend at a slower rate, while the $N=20\,000$ model shows progressive deviations in the generated amplitude without signs of converging back to the true spectrum. Finally, the generated samples of the $N=80\,000$ model have an amplitude fluctuating around the true amplitude with an accuracy within $\sim2\%$, consistent with its $\mathcal{L}_{\mathrm{test}}(t)$ and $f_{\mathrm{mem}}$ showing no sign of overfitting or memorization.

    \subsection{\label{sec_results_data_aug}Impact of data augmentation}

    \begin{figure}[htbp]
        \centering
        \includegraphics[width=0.85\columnwidth]{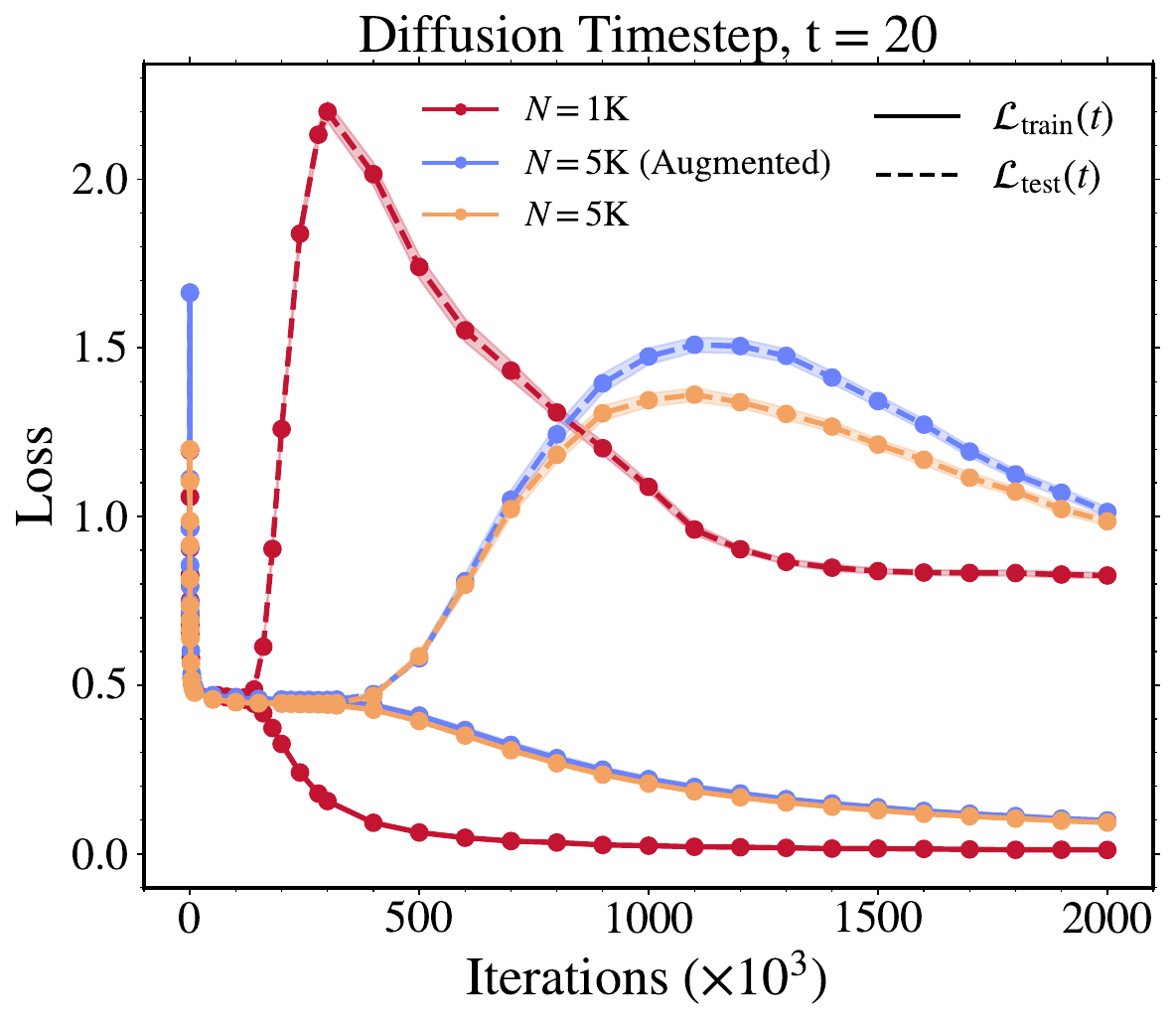}
        \vspace{0.10cm}
        \includegraphics[width=0.85\columnwidth]{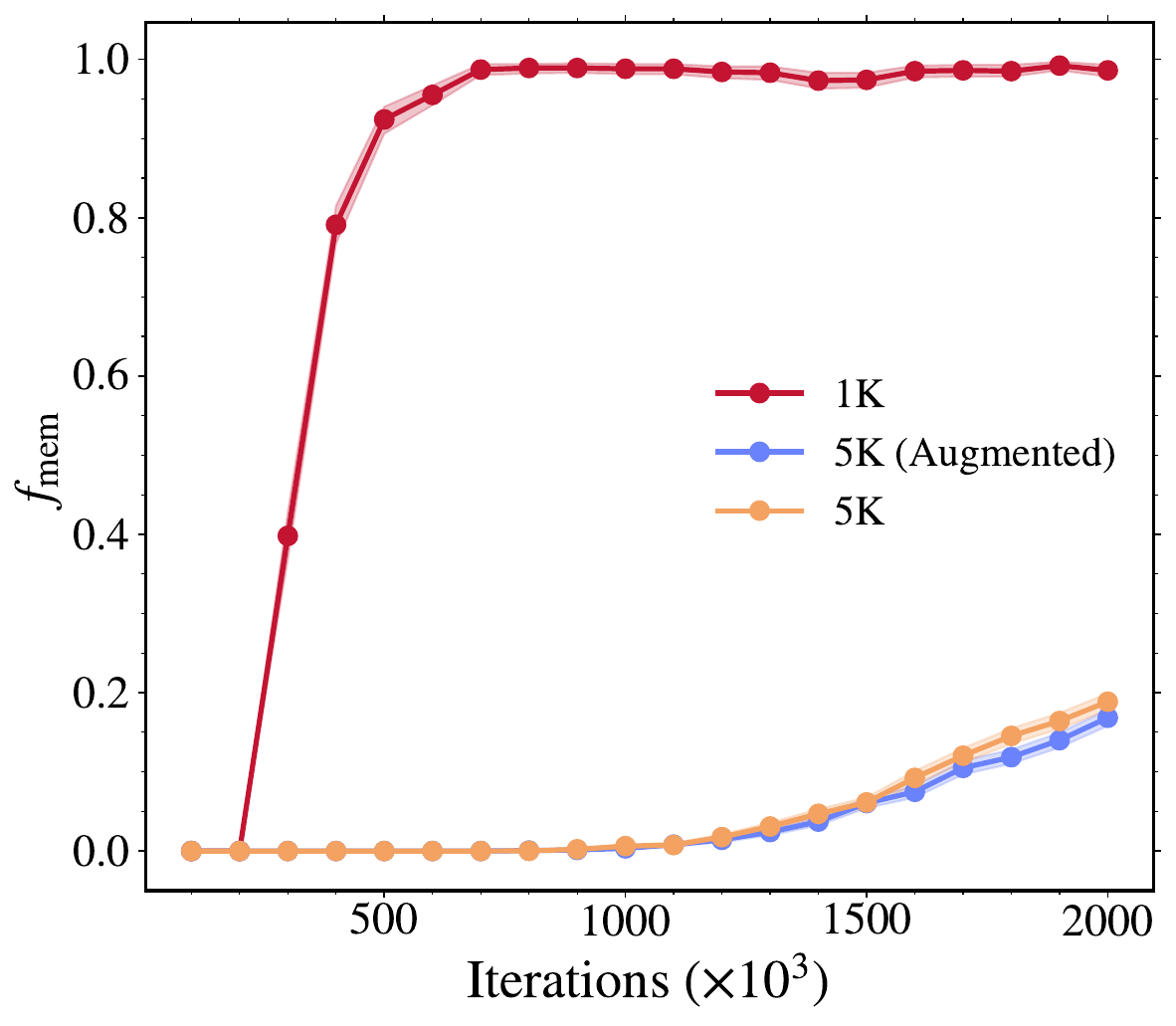}
        \caption{\label{fig:data_aug}Metrics comparison between three training runs with identical model configurations ($P=93.4\mathrm{M}$): the $N=1000$ model, a model trained on $5000$ samples obtained through data augmentation of the $N=1000$ dataset, and the model trained on $N=5000$ unaugmented samples. Top: $\mathcal{L}_{\mathrm{train}}(t)$ and $\mathcal{L}_{\mathrm{test}}(t)$ comparison at $t=20$, with shaded bands representing the $1\sigma$ dispersion over batches of $50$ training and test samples. Bottom: Corresponding memorization fractions, $f_{\mathrm{mem}}$, with shaded bands exhibiting $95\%$ confidence intervals computed from $1000$ bootstrap samples.}
    \end{figure}

    To analyze the impact of data augmentation on the training regimes of diffusion models, we compare three training runs using the $P=93.4\mathrm{M}$ model trained on DM fields: one on the original $N=1000$ samples, one on $N=5000$ data-augmented samples (see Sect.~\ref{sec_exp_setup}), and one on $N=5000$ unaugmented samples. Figure \ref{fig:data_aug} shows the resulting training and test losses at $t=20$ (top panel), and their corresponding memorization fractions, $f_{\mathrm{mem}}$ (bottom panel). The onset of overfitting is significantly delayed for the data-augmented run, occurring at $\sim2.8\times10^{5}$ iterations compared to $\sim1.2\times10^{5}$ iterations for the $N=1000$ run. Furthermore, $\mathcal{L}_{\mathrm{test}}(t)$ for the data-augmented run plateaus after overfitting and begins its gradual secondary descent considerably later than for the $N=1000$ run, whose $\mathcal{L}_{\mathrm{test}}(t)$ has already completed its secondary descent and subsequent plateau toward the end of training. This is further reflected in their memorization fractions, where the original $N=1000$ run exhibits a rapid increase in $f_{\mathrm{mem}}$ beyond $\sim2\times10^{5}$ iterations, reaching $f_{\mathrm{mem}}\approx1$ after $\sim7\times10^{5}$ iterations. In comparison, the data-augmented case shows signs of memorization beyond $\sim7\times10^{5}$ iterations, increasing much more gradually and reaching only $\sim0.17$ by the end of training. Interestingly, the data-augmented run behaves very similarly to the unaugmented $N=5000$ run across both metrics, with the overfitting regime starting at comparable points in training time. Both begin memorizing at $\sim7\times10^{5}$ iterations, with their $f_{\mathrm{mem}}$ curves following each other very closely throughout training, with the unaugmented run reaching $f_{\mathrm{mem}}\approx0.19$, slightly above the augmented run at $f_{\mathrm{mem}}\approx0.17$.
    
    Hence, data augmentation substantially delays the onset of overfitting and subsequent memorization, while also reducing the growth of the memorization fraction. The data-augmented run also exhibits training behavior similar to that of a run trained on an equally large number of independent training samples. This suggests that, for experiments where training data is scarce, particularly in scientific domains, data transformations can be an effective way to mimic a larger independent training dataset and delay the onset of overfitting and memorization.

\section{\label{sec_conclusion}Conclusion}
Diffusion models exhibit four training regimes when trained on scarce datasets: distribution learning, generalization, overfitting, and memorization. Through the training on four dataset types (DM fields, MHD fields, Gaussian fields, and CIFAR-$10$) under a fixed model configuration and dataset size, the same sequence of regimes are demonstrated in their training trajectory. However, the timings of these regimes depend on dataset complexity. By independently varying the model and dataset sizes across multiple training runs, we confirm that larger datasets delay the onset of overfitting and memorization while improving the statistical fidelity of generated samples, whereas larger model sizes accelerate the onset. This highlights the importance of choosing an appropriate model size for the available training data, as an excessive one can lead to earlier and stronger overfitting and memorization.

Our main result concerns the overfitting regime between generalization and memorization. In this regime, the generated samples do not resemble individual training samples despite their statistics being biased. As overfitting advances, the one-point PDF progressively narrows, and the power spectrum loses power primarily at intermediate scales, by more than 30\%, even for the $N=20\,000$ case where no memorization is detected. Once a sufficiently large fraction of samples is memorized, the statistics converge back toward those of the training data, showing that high statistical fidelity alone does not indicate generalization. A simple overfitting model accounts for the main features of this bias: in the last reverse steps, each generated sample is partially pulled toward a training sample, as the learned score begins to approach the empirical score of the training data. This model reproduces both the power deficit and its emphasis on intermediate scales, despite samples not yet being classified as memorized by standard criteria from the literature.

These results have strong and direct consequences for how models should be trained in data-scarce regimes. None of the metrics alone can capture all training regimes and should therefore be used in parallel. The statistics of generated samples remain the most sensitive indicators of the onset of overfitting, making them essential for scientific applications as the test loss alone cannot reliably identify overfitting.

The timescales of the generalization window depend on the data and on the balance between model and dataset size, as found in previous work. We complement these results by showing that datasets of higher intrinsic dimension tend to delay the onset of memorization, and that data augmentation with basic symmetries can reproduce the training dynamics of runs obtained with an equally large dataset of independent samples. This highlights the interest of exploiting such symmetries when available.

\begin{acknowledgments}
MN acknowledges financial support from the Centre national d’études spatiales (CNES), France (ROR: https://ror.org/04h1h0y33), as part of the PhD project ``AI-Aided Cosmology'', and from the Région Île-de-France through DIM Origines (IDF-DIM-ORIGINES-2024-1-01) under the ``AI4Cosmo'' project. The authors also thank the developers of the \textsc{Quijote} simulation suite, ``The Well'' catalog, and the CIFAR-$10$ dataset for making their data publicly available.
\end{acknowledgments}

\section*{Data availability}
The datasets used in this work are publicly available through the \href{https://quijote-simulations.readthedocs.io/en/latest/}{\textsc{Quijote}} simulation suite, \href{https://polymathic-ai.org/the_well/}{``The Well''} catalog, and the \href{https://cave.cs.toronto.edu/kriz/cifar.html}{CIFAR-$10$} dataset.

\bibliographystyle{apsrev4-2}
\bibliography{myrefs}

\begin{appendix}
\section{\label{app_experiment}Experiment}
    \subsection{\label{app_training_data}Training data}
    We provide below a more detailed description of the training and test data constructions for different data types and their preprocessing prior to training, building on top of Sect.~\ref{sec_exp_setup}.
    
    \paragraph*{DM density fields.} The \textsc{Quijote} simulation suite \citep{Villaescusa_Navarro_2020}, currently consists of more than $82\,000$ full $N$-body simulations that span over $7000$ cosmological models. We use simulations produced under the fiducial cosmology of \cite{Planck2018}, which evolve $512^{3}$ DM particles from initial conditions at $z=127$ to $z=0$ in a periodic box of side length $1~h^{-1}\mathrm{Gpc}$. The particle distribution of simulations at $z=0$ is interpolated onto a uniform cubic grid of resolution $256^{3}$ through the piecewise-cubic spline mass assignment scheme to extract its corresponding three-dimensional DM density field, with each grid cell spanning $\sim~3.91~h^{-1}\mathrm{Mpc}$. The training datasets are constructed by taking two-dimensional patches from $64$ simulation cubes, as in \cite{refId0}. To reduce spatial correlations between samples, we extract patches from every second slice of each simulation cube. Each extracted patch has a resolution of $32\times32$ pixels, spanning a physical side length of $125~h^{-1}\mathrm{Mpc}$. 
    
    \paragraph*{MHD turbulence density fields.} We consider the $64^{3}$ resolution density fields of MHD turbulence simulations from `The Well' catalog \citep{burkhart2020catalogue, ohana2024well}, downsampled from their native $256^{3}$ resolution. Each trajectory is evolved over $100$ timesteps at an interval of $\Delta t=0.01$ dimensionless units. The simulations are evaluated from all combinations of the Alfvénic Mach numbers, $\mathcal{M}_{A}\in\{0.7, 2.0\}$, and the sonic Mach numbers, $\mathcal{M}_{s}\in\{0.5, 0.7, 1.5, 2.0, 7.0\}$. Density fields of parameter combinations with $\mathcal{M}_{s}\geq1.5$ result in negative values while also reaching orders of magnitude, $\rho\sim10^{2}$. As a result, we restrict our datasets to the simulations with strictly positive density values of order unity. Particularly, we consider fields under the parameter combination, $(\mathcal{M}_{A}, \mathcal{M}_{s})=(0.7, 0.7)$, as its distribution is the most skewed, providing a non-Gaussian counterpart to our aforementioned Gaussian fields. We additionally exclude the combination, $(\mathcal{M}_{A}, \mathcal{M}_{s}) = (0.7, 0.5)$, as it contains fewer training trajectories than the others, which would otherwise result in an uneven weighting of parameter combinations. For our chosen parameter combination, the catalog provides eight training trajectories, and one trajectory each for the test and validation. Our training set is constructed from the training trajectories only, whereas our test set is taken from both the provided test and validation trajectories to increase the diversity of extracted samples. From each trajectory, we select $16$ snapshots evenly spaced in time to reduce the correlations between snapshots of the same trajectory, and extract $5000$ samples of $32\times32$ patches from randomly selected two-dimensional slices of each snapshot.

    \paragraph*{Normalization.} All training datasets are rescaled to the range $[-1, 1]$ using the global minimum and maximum of the training set. The same values are also applied to the test data for the training and test loss evaluations. For DM fields, we first apply a logarithmic transformation to the density contrast, $\log{(1 + \delta)}$. As the density contrast spans several orders of magnitude with a large tail-end in its distribution toward high densities, this transformation significantly compresses the dynamic range of the field.
    
    \subsection{\label{model_arc_setup_section}Diffusion model architecture}
    For every training run, we employ a denoising diffusion probabilistic model \citep{ho2020denoisingdiffusionprobabilisticmodels} with the U-Net described in Sect.~\ref{sec_exp_setup}. The spatial resolution of feature maps is halved in each downsampling block through max-pooling, going from $32\times32$ down to $2\times2$ at the bottleneck, while upsampling is done through nearest neighbor interpolation. Hyperparameters fixed across all training runs are provided in Table~\ref{tab:fixed_arc}, while architecture differences resulting in different $P$ are shown in Table~\ref{tab:varying_p_arc}.
    \begin{table}[ht]
      \centering
      \caption{\label{tab:fixed_arc}Fixed hyperparameters across all training runs.}
      \begin{tabular}{lc}
        \toprule
        Diffusion timesteps, $T$ & $1000$ \\
        Variance schedule, $\beta$  & $10^{-4}$ to $0.02$ (linear) \\
        Convolutional kernel & $3\times3$, `reflect' padding \\
        Activation & SiLU \\
        Normalization & GroupNorm ($8$ groups) \\
        Optimizer & AdamW \\
        Self-attention heads & $4$ \\
        Batch size & $32$ \\
        Training iterations & $2\times10^{6}$ \\
        EMA decay & $0.995$ \\
        Learning rate & $10^{-6}$ \\
        Loss & MSE \\
        \bottomrule
      \end{tabular}
    \end{table}

    \begin{table*}[t]
      \centering
      \caption{\label{tab:varying_p_arc}Model architectures for varying number of model parameters, $P$.}
      \begin{tabular}{lccc}
        \toprule
        & $8.1\mathrm{M}$ & $41.5\mathrm{M}$ & $93.4\mathrm{M}$ \\
        \midrule
        Downsampling channels & $(128, 128, 128, 128)$ & $(128, 256, 384, 512)$ & $(128, 256, 512, 512)$\\
        Bottleneck channels & $(128, 128, 128)$ & $(512, 512, 256)$ & $(1024, 1024, 512)$\\
        Upsampling channels & $(128, 64, 64, 64)$ & $(128, 128, 64, 64)$ & $(256, 128, 64, 64)$\\
        Self-attention layers & $4$ & $6$ & $8$\\
        Self-attention resolutions & $2, 4, 8$ & $2, 4, 8, 16$ & $2, 4, 8, 16, 32$\\
        \bottomrule
      \end{tabular}
    \end{table*}

    \section{\label{app_ingegrated_loss}Metrics}
    \subsection{Integrated loss}
    We evaluate the integrated training and test losses, $\mathcal{L}_{\mathrm{train}}$ and $\mathcal{L}_{\mathrm{test}}$, respectively, computed according to Eq.~(\ref{eq:loss_mse}) at regular model checkpoints for the four dataset types: DM fields, MHD fields, Gaussian fields, and CIFAR-$10$. The integrated losses for all four datasets broadly exhibit the same qualitative evolution of training regimes as their corresponding losses at $t=20$, although the deviations between $\mathcal{L}_{\mathrm{train}}$ and $\mathcal{L}_{\mathrm{test}}$ are less prominent. Consequently, the ordering of the overfitting onset, taken as the minimum of $\mathcal{L}_{\mathrm{test}}$, is also harder to distinguish in comparison to the losses at $t=20$. In particular, DM and MHD test losses both reach their minimum at $\sim3.5\times10^{5}$ iterations, whereas the DM test loss at $t=20$ reaches its minimum considerably later than the MHD test loss. This highlights the importance of monitoring losses at early diffusion timesteps, where their deviation is more pronounced.
    
    \begin{figure}[htbp]
        \centering
        \includegraphics[width=0.49\linewidth]{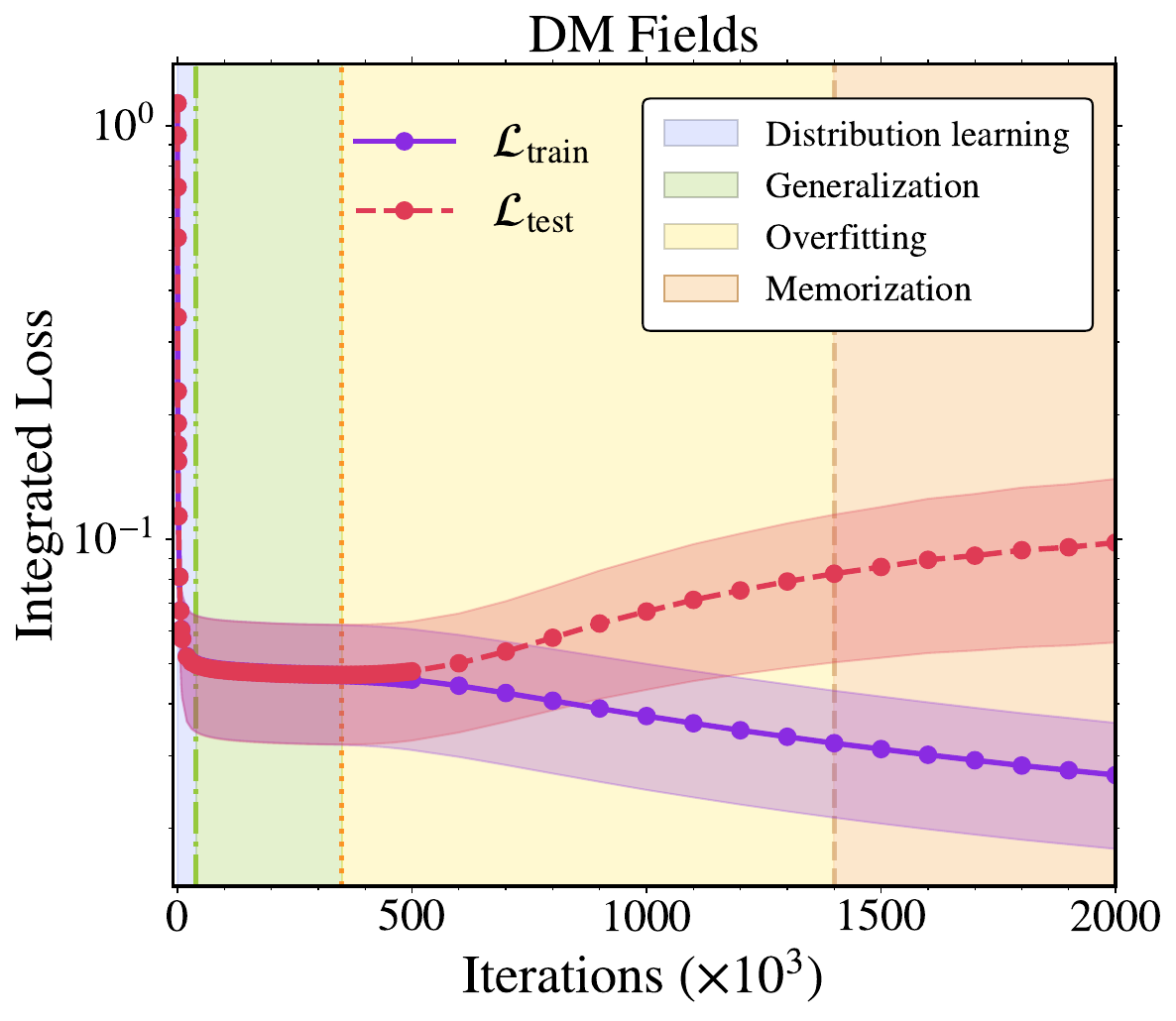}
        \includegraphics[width=0.49\linewidth]{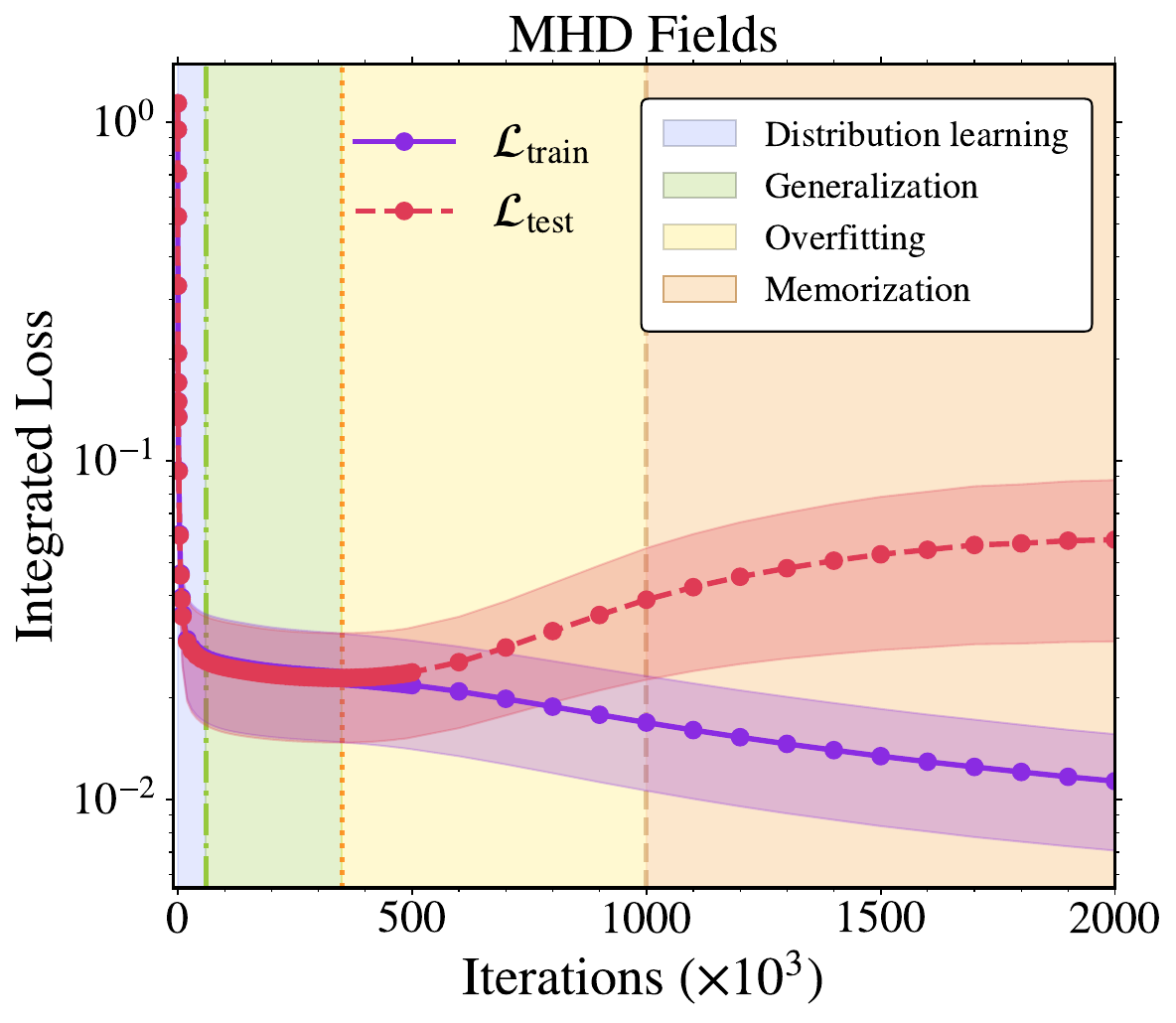}
        \includegraphics[width=0.49\linewidth]{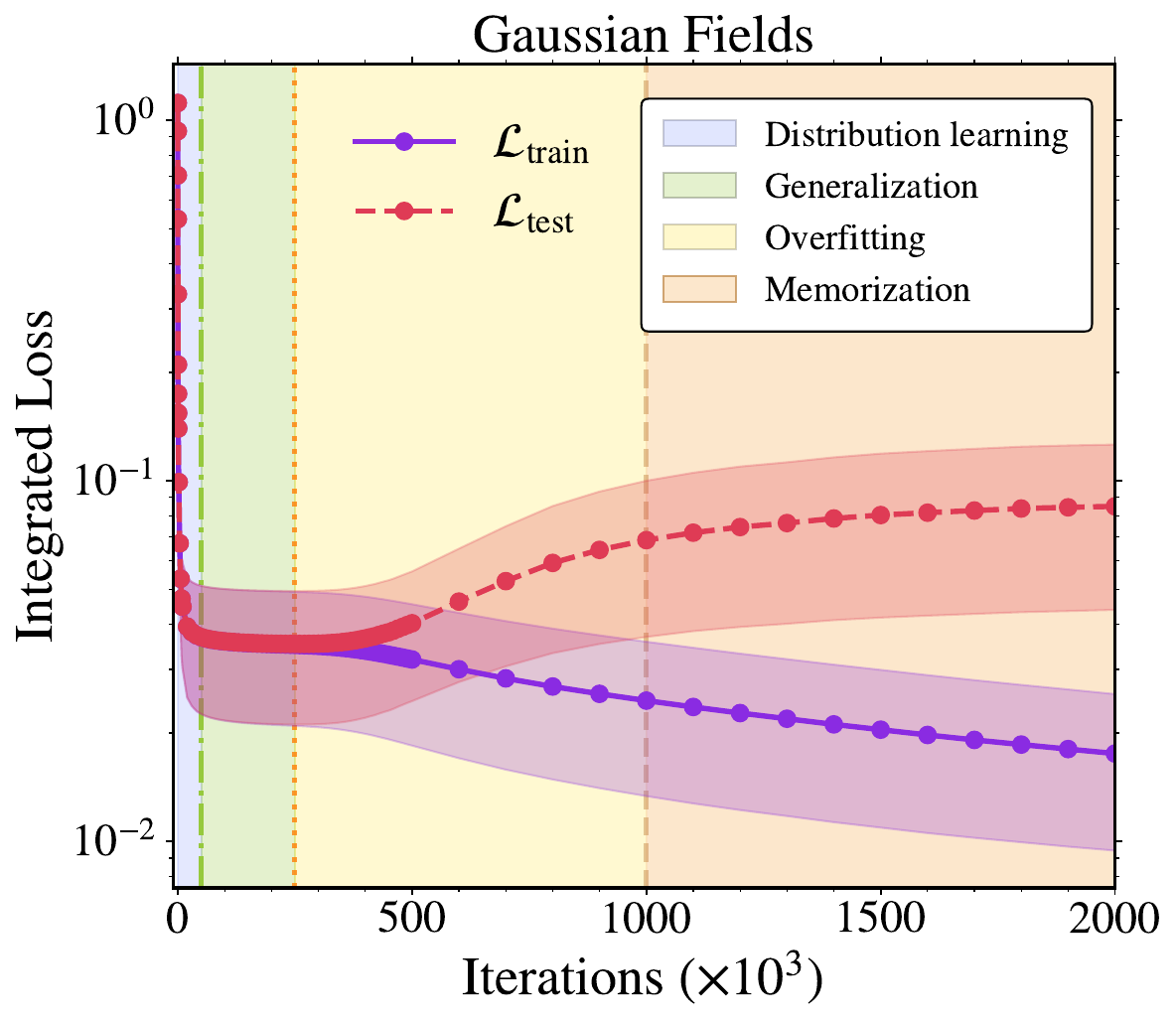}
        \includegraphics[width=0.49\linewidth]{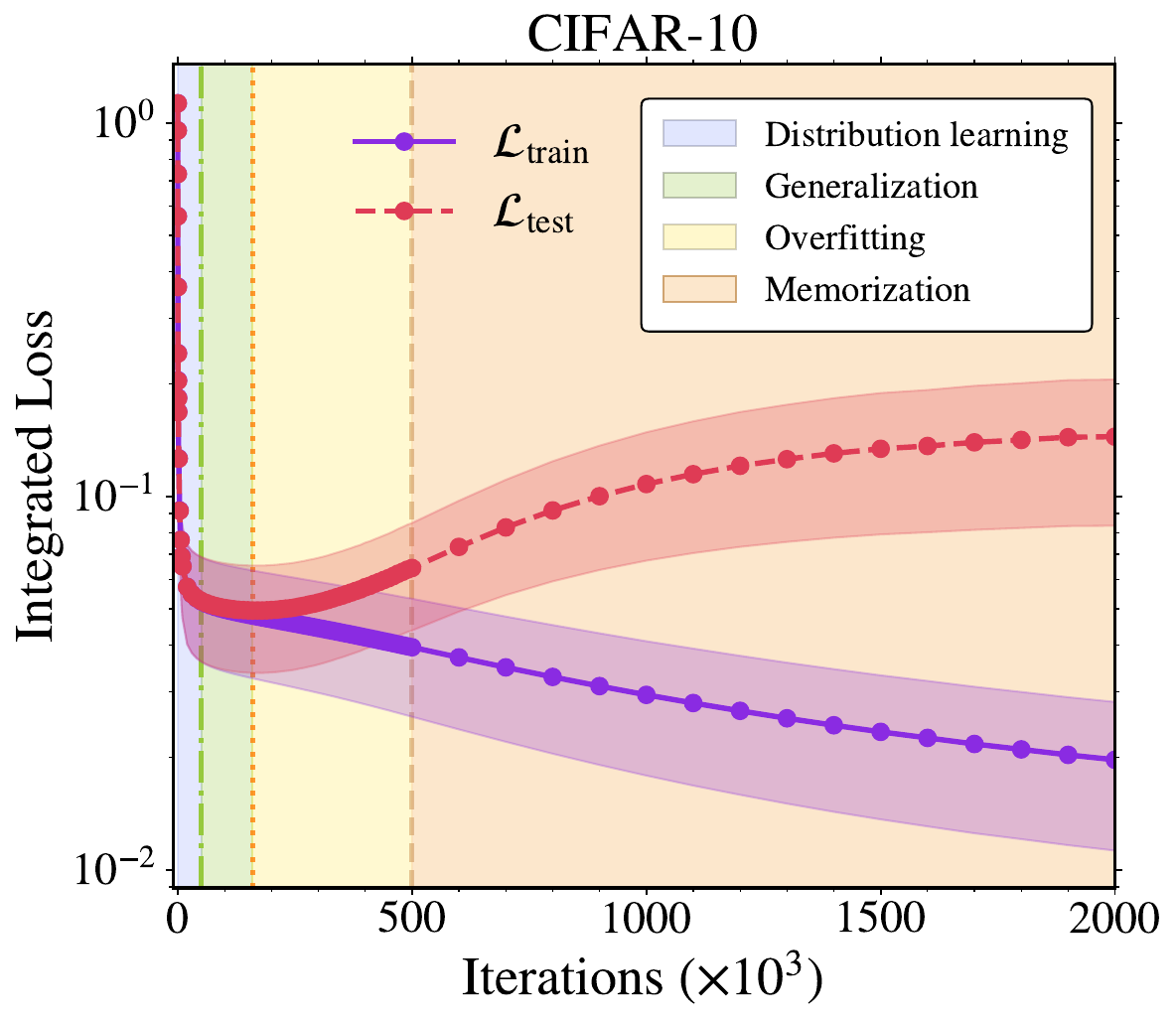}
        \caption{\label{fig:integrated_losses}Integrated training loss, $\mathcal{L}_{\mathrm{train}}$, and test loss, $\mathcal{L}_{\mathrm{test}}$, for the four dataset types: DM fields, MHD fields, Gaussian fields, and CIFAR-$10$. Losses are averaged over $100\,000$ timestep draws on $5000$ training and test samples. Shaded bands represent the $1\sigma$ dispersion over batches of $50$ training and test samples.}
    \end{figure}
    
    \subsection{\label{app_privet_zooms}PRIVET}
    \begin{figure}[htbp]
        \centering
        \includegraphics[width=0.62\linewidth]{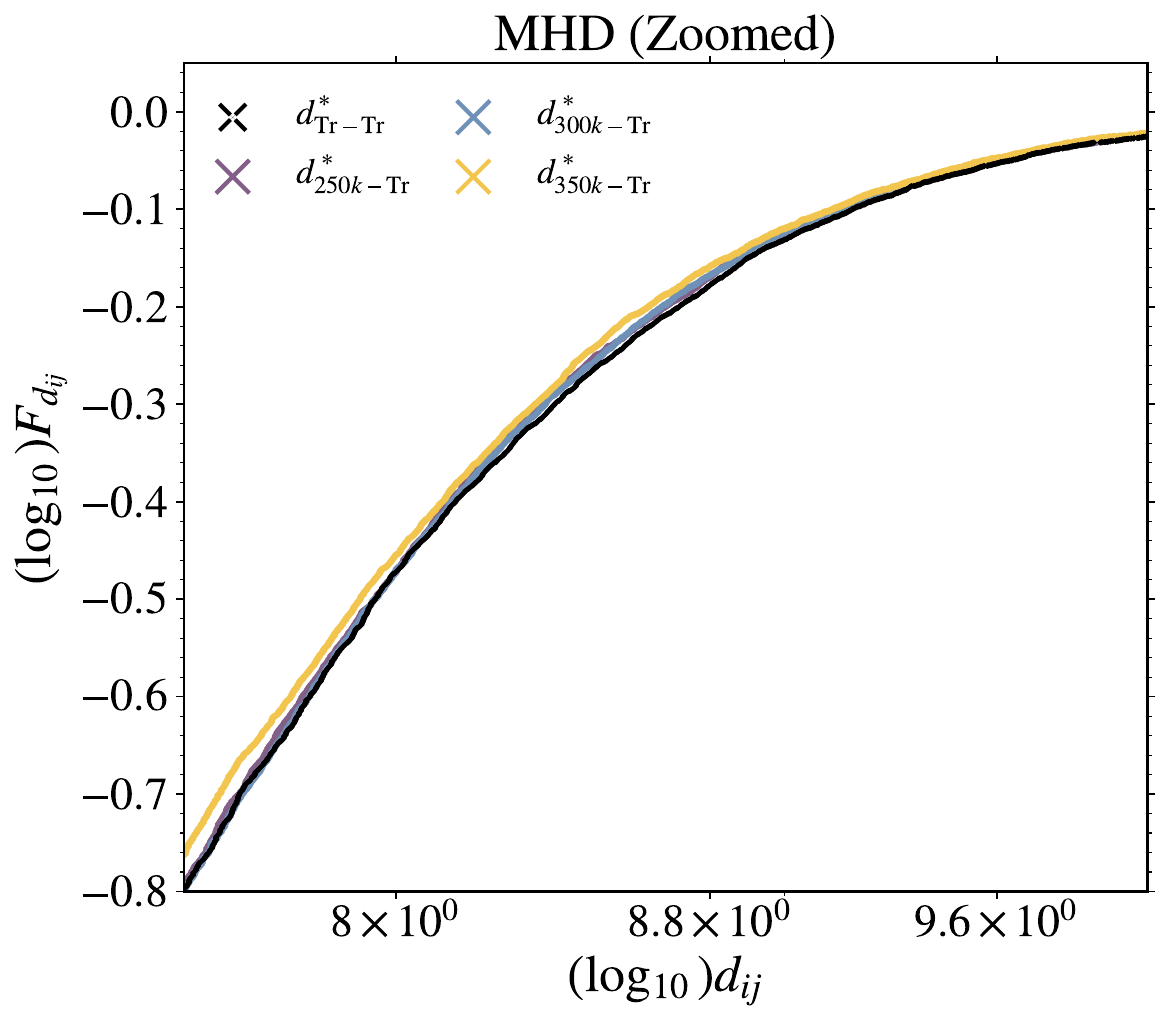}
        \includegraphics[width=0.62\linewidth]{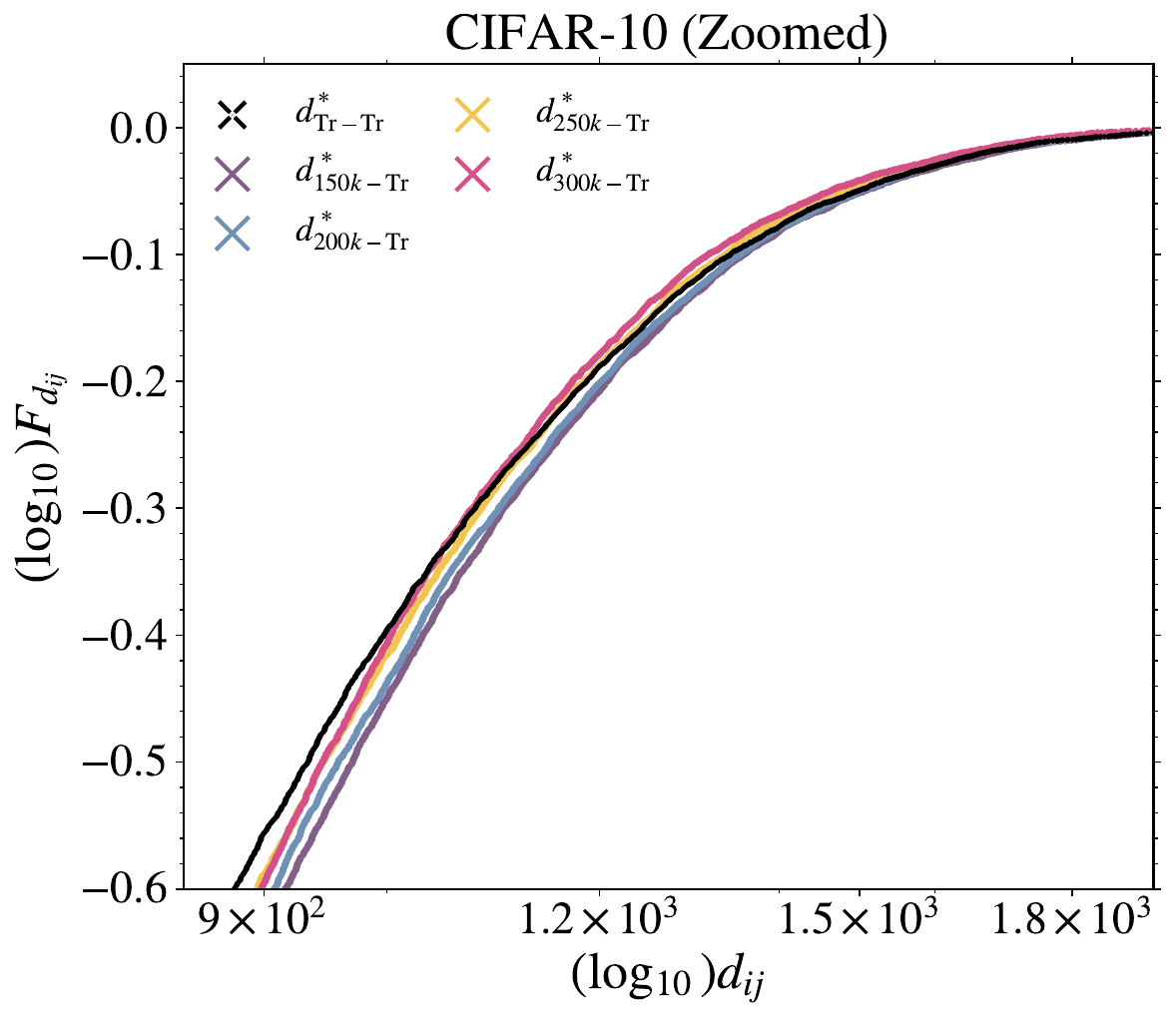}
        \caption{\label{fig:privet_zooms}Zoomed-in view of PRIVET results for MHD fields (top panel) and CIFAR-$10$ (bottom panel), computing using $5000$ training and generated samples with the $P=41.5\mathrm{M}$ model configuration. Colored curves show the distribution of nearest neighbor distances between generated and training samples across a window of training iterations containing the onset of overfitting identified by the training and test losses at $t=20$, while the black curve shows the nearest neighbor distances within the training set, $d^{*}_{\mathrm{Tr-Tr}}$.}
    \end{figure}
    Figure~\ref{fig:privet_zooms} shows a zoomed-in view of the PRIVET results for MHD fields (top panel) and CIFAR-$10$ (bottom panel). Based on the minima of the test losses at $t=20$ (see Fig.~\ref{fig:multi_data_same_config}), the onset of overfitting for MHD fields and CIFAR-$10$ is identified at $\sim3.2\times10^{5}$ and $\sim1.7\times10^{5}$ iterations, respectively. We find that the PRIVET curves corresponding to $3\times10^{5}$ iterations and below exhibit a small leftward offset relative to the reference curve, which remains approximately constant over this range. At later checkpoints, particularly from $3.5\times10^{5}$ iterations onward, the curves progressively shift toward smaller distances (see Fig.~\ref{fig:privet_f_mem_varying_datasets}), consistent with the overfitting point identified by $\mathcal{L}_{\mathrm{test}}(t=20)$. However, for CIFAR-$10$, this progressive shift is evident from $2.5\times10^{5}$ iterations onward, considerably after the onset of overfitting identified by $\mathcal{L}_{\mathrm{test}}(t=20)$. This delay may reflect the poor fidelity of generated data at early training iterations.

\end{appendix}

\end{document}